\pdfoutput=1
\documentclass[10pt,twocolumn,letterpaper]{article}

\usepackage[pagenumbers]{cvpr}

\usepackage{microtype}
\usepackage{xspace}
\newcommand{\ours}{C$^2$\xspace}
\usepackage{bm}
\usepackage{amssymb}
\usepackage{amsthm}
\AtEndPreamble{\newtheorem{proposition}{Proposition}}

\usepackage{multirow}
\usepackage{array}
\definecolor{dgreen}{HTML}{009A55}
\definecolor{dgray}{HTML}{7F807F}
\usepackage{tcolorbox}
\tcbuselibrary{skins}
\definecolor{sentbg}{HTML}{F4F5F7}
\definecolor{sentframe}{HTML}{D5D9E0}
\definecolor{sentlabel}{HTML}{5A5F69}
\definecolor{senttext}{HTML}{483D8B}
\definecolor{sentslot}{HTML}{B4603F}
\newcommand{\sentfont}{\fontfamily{txtt}\selectfont}
\DeclareRobustCommand{\ph}[1]{\textcolor{sentslot}{\char`\{#1\char`\}}}
\DeclareRobustCommand{\sent}[1]{{\sentfont\textcolor{senttext}{#1}}}
\newcommand{\up}[1]{\textcolor{dgreen}{$\uparrow$\,#1}}
\newcommand{\dn}[1]{\textcolor{dgreen}{$\downarrow$\,#1}}
\newcommand{\nc}[1]{\textcolor{dgray}{#1}}

\definecolor{cvprblue}{rgb}{0.21,0.49,0.74}
\usepackage[pagebackref,breaklinks,colorlinks,allcolors=cvprblue]{hyperref}
\hypersetup{
  pdftitle={Cell Cache (C2): Unlocking Updates in Compressed Memory},
  pdfauthor={Shouyi Liu, Yihong Dong, Xiaokang Yang, Yuntian Chen}
}
\usepackage{etoc}

\title{Cell Cache (\texorpdfstring{C$^2$}{C2}): Unlocking Updates in Compressed Memory}

\author{
Shouyi Liu$^{1,2}$ \qquad Yihong Dong$^{1}$ \qquad Xiaokang Yang$^{1}$ \qquad Yuntian Chen$^{2,\dagger}$\\
$^{1}$Shanghai Jiao Tong University \qquad $^{2}$Eastern Institute of Technology, Ningbo\\
{\tt\small \{shouyiliu, dongyh, xkyang\}@sjtu.edu.cn \quad ychen@eitech.edu.cn}
}

\begin{document}
\etocdepthtag.toc{mtmain}
\maketitle
{\begin{NoHyper}\renewcommand{\thefootnote}{\fnsymbol{footnote}}\footnotetext[2]{Corresponding author.}\end{NoHyper}}
\begin{abstract}
Long-context and streaming models increasingly rely on compressed memory to avoid an ever-growing key-value cache, folding each incoming token into one of a fixed set of slots.
However, the merge that keeps such memory compact also makes the stored content hard to update.
In this paper, we identify two reasons why merge-based memories resist updates: the order of writes is lost, and each new write is diluted by the tokens previously accumulated in the same slot.
Formally, commutative summation makes a slot invariant to the order of writes, and scale-invariant normalization limits each write to an $O(1/M)$ change in a slot holding $M$ similar tokens.
Motivated by these findings, we propose Cell Cache (C$^2$), a training-free memory that organizes each slot into a few addressable cells, each holding a key, a value, and a last-write time.
A write whose key matches a cell overwrites that cell with a gain independent of $M$, and the remaining cells are left unchanged.
We evaluate \ours on text with a frozen KVM-350M and on streaming video with a frozen Qwen2.5-VL-7B.
On text, \ours raises the accuracy after four consecutive corrections from 7.0\% to 95.3\%, whereas doubling the number of slots yields 2.3\%.
\ours also preserves retention and language modeling quality while using one-twentieth of the per-slot storage of a delta-rule memory.
On streaming video, \ours raises the update accuracy on held-out synthetic streams from 21.9\% to 97.4\% and improves the accuracy on RTV-Bench by 5.5 points over a merge-based memory.
These results indicate that compressed memory can be made updatable by changing the write rule rather than the memory capacity.
\end{abstract}

\section{Introduction}
\label{sec:intro}

Transformer-based language and vision-language models~\cite{vaswani2017attention} are increasingly deployed on long and continuous inputs, such as book-length documents and live video streams~\cite{xiao2023streamingllm,chen2024videollmonline,zhang2024flashvstream}.
However, the key--value (KV) cache of these models grows linearly with the input, which makes long streams expensive to process.
For Qwen2.5-VL-7B~\cite{bai2025qwen25vl}, one hour of video at 1\,fps and 128 tokens per frame already occupies about 26\,GB of KV cache.

\begin{figure}[t]
  \centering
  \includegraphics[width=\linewidth]{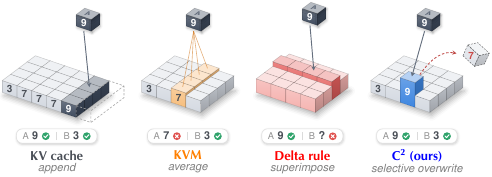}\\[1pt]
  {\small \textbf{(a)} Writing a correction to four memories.}\\[5pt]
  \includegraphics[width=\linewidth]{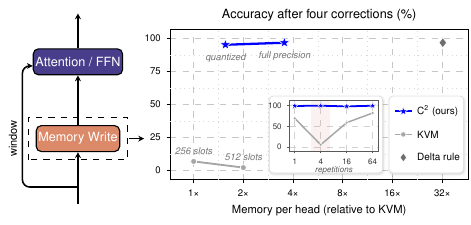}\\[1pt]
  {\small \textbf{(b)} Memory write and update accuracy.}\\[5pt]
  \includegraphics[width=\linewidth]{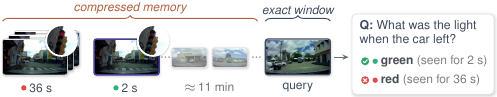}\\[1pt]
  {\small \textbf{(c)} Querying a changed state in a long video.}
  \caption{\textbf{Cell Cache (\ours) overwrites a single cell per write, which keeps compressed memory up to date.}
  (a) A KV cache grows, KVM dilutes a correction over a slot, and a delta-rule memory perturbs other facts, whereas \ours replaces only the outdated cell.
  (b) \ours changes only the write of a merge-based memory and restores updates at a small memory cost, whereas extra slots do not help and a per-slot delta rule needs far more memory (KVM-350M host, test split; inset: validation split).
  (c) In a real driving video, a 2\,s green light ends 11\,min before the question, so the answer survives only in a memory dominated by 36\,s of red.}
  \label{fig:teaser}
\end{figure}

To reduce the memory cost, prior work has explored bounded memories that compress the history into a fixed number of slots~\cite{rae2019compressive,goldstein2026kvm,karami2025lattice,karami2025trellis,behrouz2024titans}.
A representative design is Key-Value Means (KVM)~\cite{goldstein2026kvm}, which merges each incoming token into the most similar slot.
Streaming video models follow the same principle and merge similar visual tokens into a compact memory bank~\cite{song2023moviechat,he2024malmm,minh2026protokv}.

Real-world streams, however, are non-stationary.
A document may revise an earlier statement~\cite{zhou2026positions,mao2026contiguity,shepard2026precomputed}, and an object in a video may change state~\cite{xun2025rtvbench,yu2026vstat}.
How a memory absorbs such changes depends on its write rule, namely how the key--value pair of a new token, termed a write, modifies the stored state~\cite{schlag2021linear,karami2025lattice}.
As illustrated in \cref{fig:teaser}, a full KV cache appends every write and grows as $O(N)$~\cite{vaswani2017attention}, a merge-based memory blends the new value with the content already stored in a slot~\cite{goldstein2026kvm}, and a delta-rule memory replaces values in a shared matrix, which perturbs the values of similar keys, and a matrix per slot multiplies the memory cost~\cite{schlag2021linear,yang2024gateddelta,swain2026tensorcache}.
None of these write rules replaces an outdated value in a compact memory while keeping the remaining content intact.

In our experiments with merge-based memory, a pretrained KVM-350M~\cite{goldstein2026kvm} recovers the final value after four successive corrections in only 7.0\% of cases with 256 slots per head and in 2.3\% with 512.
The bottleneck is therefore the write rule rather than the memory size, which raises the central question of this work:
\emph{Why do merge-based memories resist updates, and how can a compressed memory incorporate an update without disturbing the information that remains valid?}

To address this question, we conduct a systematic study of how merge-based memories absorb a write, combining analytical derivations with controlled experiments on a frozen KVM.
The study yields three insights:
1)~owing to the scale invariance of normalization, a write changes a slot that holds $M$ similar tokens by only $O(1/M)$, and routing makes this dilution most severe after a few repetitions of the old value, when the correction lands in the slot that the old value dominates,
2)~commutative summation discards the order of writes, and
3)~a slot that stores only sums cannot replace one association without disturbing the others, so a selective update requires a state that keeps the key--value pairing.
Causal interventions on the accumulated slot state further confirm that dilution suppresses updates.

Motivated by these insights, we propose Cell Cache (\ours), a training-free memory that splits each slot into a few addressable cells and updates individual cells rather than the whole slot.
A write whose key matches a cell overwrites that cell with a gain independent of $M$, and any other write occupies a free cell or evicts an existing cell.
We evaluate \ours on text with a frozen KVM-350M and on streaming video with a frozen Qwen2.5-VL-7B, covering synthetic streams with controlled state changes and RTV-Bench~\cite{xun2025rtvbench}.
On text, \ours raises the accuracy after four successive corrections from 7.0\% to 95.3\% while leaving retention and language modeling quality intact.
Compared with a per-slot delta-rule memory, \ours updates as reliably with an order of magnitude less storage per slot.
On streaming video, \ours raises the update accuracy on held-out synthetic streams from 21.9\% to 97.4\% while keeping 96.9\% of the unchanged facts, and improves the accuracy on RTV-Bench by 5.5 points.
A larger write step, as in ProtoKV~\cite{minh2026protokv}, lifts the update accuracy only to 70.3\% and lowers retention to 71.9\%.

Our contributions are summarized as follows:
\begin{itemize}[leftmargin=*,itemsep=1pt,topsep=2pt]
  \item We present three insights into why merge-based compressed memories resist updates, supported by analytical derivations and controlled experiments under a pre-specified analysis protocol.
  \item We propose \ours, a training-free memory that replaces whole-slot averaging with cell-level overwriting and can be inserted into frozen models with a moderate storage overhead.
  \item We demonstrate on text and streaming video that \ours restores updates while preserving retention, whereas adding slots or increasing the step size of the write does not.
\end{itemize}

\section{Related Work}
\label{sec:related}
\begin{figure*}[t]
  \centering
  \includegraphics[width=\linewidth]{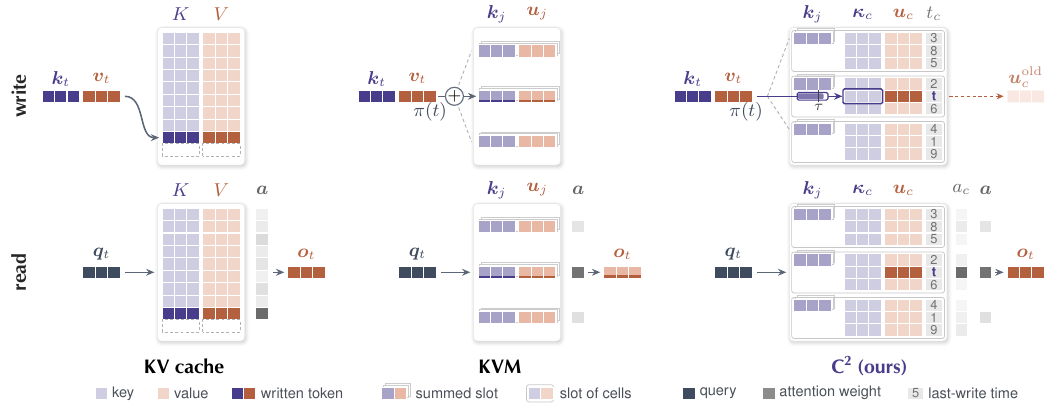}
  \caption{\textbf{Write and read in three memories.}
  Purple tiles are keys, orange tiles are values, and the exact window is omitted.
  A full KV cache appends the token, and a merge-based memory such as KVM adds the token to the sum of the most similar slot $\pi(t)$.
  \ours keeps the slots and stores each slot value as a few cells, each with a key $\bm\kappa_c$, a value $\bm u_c$, and a last-write time $t_c$.
  A write overwrites only the cell whose key matches the token ($\bm\kappa_c^{\top}\hat{\bm k}_t\ge\tau$), and a read weights the cells ($a_c$) before attending over the slots ($\bm a$).}
  \label{fig:architecture}
\end{figure*}

\textbf{Compressed memory} is one of several ways to limit the KV cache of a Transformer on long and continuous inputs.
Eviction methods keep a subset of tokens selected by position, attention, or redundancy~\cite{xiao2023streamingllm,zhang2023h2o,li2024snapkv}, and streaming video models apply similar criteria to visual tokens~\cite{kim2025infinipotv,yang2025streammem,song2026causalmem,dong2026objectstream}.
Retrieval methods offload the full cache to external storage and reload the entries relevant to each question~\cite{di2025rekv}, so the storage still grows with the input.
Compressed memories write each token into a fixed set of slots, as in memory architectures for language modeling~\cite{rae2019compressive,goldstein2026kvm,karami2025lattice,karami2025trellis,he2024camelot}, KV cache merging~\cite{zhang2024cam,wan2024d2o,wang2024kvmerger,liu2025zsmerge,tian2025keepkv}, and memory banks for long and streaming video~\cite{he2024malmm,zhang2024flashvstream,huang2025videochatonline,zhang2026hermes,xie2026fluxmem,minh2026protokv}.
They typically merge a token into a stored entry by a sum, a count-weighted average, or a moving average, and are evaluated on recall of past content~\cite{li2025ovobench,lin2024streamingbench}, and the delayed-query study of ProtoKV~\cite{minh2026protokv} keeps only questions whose answers do not depend on the query time.
\ours stays within this family and redesigns its write rule.

\noindent\textbf{Updating memory} requires a write to replace a stored association rather than add to it.
Fast-weight memories write through the delta rule~\cite{schlag2021linear,yang2024deltanet,yang2024gateddelta} or learned variants with gates, forgetting, or orthogonal projections~\cite{behrouz2024titans,munkhdalai2024infini,karami2025lattice,karami2025trellis,swain2026tensorcache}, and hybrid memories keep the pairs that a linear state recalls poorly in an exact cache~\cite{mcdermott2025lola}.
Addressable memories erase and rewrite locations selected by content~\cite{graves2014ntm,graves2016dnc}.
Editing methods modify a stored fact when the edit is given explicitly, in the model weights~\cite{meng2022rome,meng2023memit}, in an attached memory~\cite{hartvigsen2023grace,das2024larimar}, or in KV caches built before the edit~\cite{zhou2026positions,mao2026contiguity,shepard2026precomputed}.
These approaches learn their write rules during training or require an explicit signal that identifies the outdated entry, and even full attention often returns an outdated value when one key is updated many times~\cite{wang2025unable}.
In a merge-based memory, a correction arrives as an ordinary token, and the accumulated slot content locks the outdated value in place.
\ours unlocks such updates by introducing content-addressed overwriting and eviction into the slots of a frozen merge-based memory.

\section{Background}
\label{sec:background}

\noindent\textbf{Write rules.}
We describe one attention head with key, value, and query vectors $\bm k_t,\bm v_t,\bm q_t\in\mathbb R^{d_h}$ at position $t$.
A memory is a state $\mathcal S_t$ that a write rule $W$ updates with each key--value pair and that a read rule $R$ queries for the output $\bm o_t$,
\begin{equation}
\mathcal S_t = W\big(\mathcal S_{t-1};\,\bm k_t,\bm v_t\big),\qquad \bm o_t = R\big(\mathcal S_t;\,\bm q_t\big).
\label{eq:paradigm}
\end{equation}
Memories differ mainly in $W$.
A full KV cache appends the pair, $\mathcal S_t=\mathcal S_{t-1}\cup\{(\bm k_t,\bm v_t)\}$, and reads with softmax attention, so the cache grows as $O(t)$.
A delta-rule memory stores a matrix $\bm S_t$ and writes the residual of the current retrieval, $\bm S_t=\bm S_{t-1}+\beta_t(\bm v_t-\bm S_{t-1}\bm k_t)\bm k_t^{\top}$~\cite{schlag2021linear,yang2024deltanet}.
A compressed memory keeps a fixed number of slots and merges each pair into one of them.

\noindent\textbf{Merge-based memory.}
A merge-based memory attends exactly to the most recent tokens and merges older tokens into a fixed set of slots, as in KVM~\cite{goldstein2026kvm} for language and in memory banks for streaming video~\cite{minh2026protokv}.
Slot $j$ holds a key sum $\bm k_j$, a value sum $\bm u_j$, and a read radius $\rho_j$.
A token that leaves the exact window is routed to the slot with the most similar normalized key and is added to the sums of that slot with a merge gate $g_t$,
\begin{equation}
\begin{aligned}
\pi(t)&=\arg\max_{j}\,\bar{\bm k}_t^{\top}\mathrm{LN}(\bm k_j),\\
\bm k_{\pi(t)}&\leftarrow\bm k_{\pi(t)}+g_t\bar{\bm k}_t,\qquad \bm u_{\pi(t)}\leftarrow\bm u_{\pi(t)}+g_t\bm v_t .
\end{aligned}
\label{eq:kvm_write}
\end{equation}
The read normalizes both sums,
\begin{equation}
\tilde{\bm k}_j=\mathrm{LN}(\bm k_j),\qquad \bm w_j=\rho_j\,\bm u_j/\|\bm u_j\|,
\label{eq:kvm_read}
\end{equation}
and the query attends to the slots $(\tilde{\bm k}_j,\bm w_j)$ and to the exact window within a single softmax.
We denote by $M_j$ the number of tokens merged into slot $j$.
In KVM, $\bar{\bm k}_t$ is the LayerNorm of the token key with the rotary channels set to zero, the gate is $g_t=1+\mathrm{ELU}(\bm w_g^{\top}\bm x_t)$ from the residual stream $\bm x_t$, and $\rho_j$ is fixed when the slot is created.
The video memory of \cref{sec:exp_video} merges the visual tokens of a frozen vision-language model by analogous routing and summation.
\cref{fig:architecture} contrasts the write and read of a merge-based memory with those of a full KV cache.

\section{Write Property Analysis}
\label{sec:analysis}

\begin{figure}[t]
  \centering
  \includegraphics[width=\linewidth]{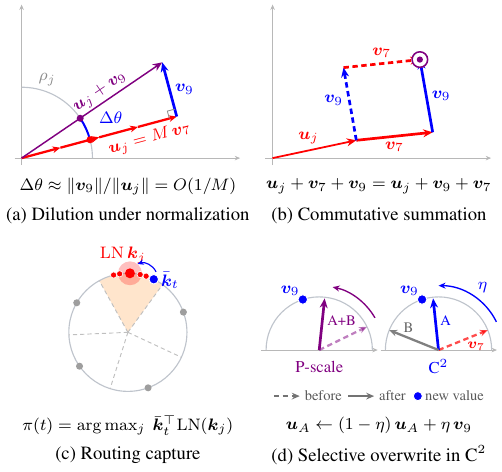}
  \caption{\textbf{Geometry of a write.}
  (a) After $M$ copies of $\bm v_7$ in a slot, a new value $\bm v_9$ turns the normalized readout (radius $\rho_j$) by $\Delta\theta=O(1/M)$.
  (b) Two writes reach the same slot sum in either order.
  (c) Top-1 routing splits the LayerNorm sphere into slot regions, and the correction key $\bar{\bm k}_t$ falls into the region of the old value.
  (d) A rescaled slot sum (P-scale) holds the facts $A$ and $B$ in one vector, so a write of $\bm v_9$ turns both, whereas \ours turns only the matched cell $A$, with a gain $\eta$ independent of $M$, and keeps cell $B$.}
  \label{fig:mechanism}
\end{figure}

A memory that follows a non-stationary stream must let a new value replace an outdated one.
In this section, we examine three properties that such updates require, namely mass independence, order sensitivity, and selectivity (\cref{fig:mechanism}).
For each property, we derive how a merge-based memory behaves and test the prediction on a frozen KVM, and \cref{sec:supp_proofs} of the supplementary material gives the proofs.

\noindent\textbf{Setup.}
We use a frozen KVM-350M~\cite{goldstein2026kvm} with 256 slots per head and an exact window of 512 tokens.
Each stream is a prose window of 3,584 tokens with $N$ copies of an old fact (``The position number of locker $k$ is $v_{\mathrm{old}}$.''), one fact on the color of the locker, and a correction to $v_{\mathrm{new}}$.
We ask for the current number (Q1) and the color (Q2), normalize the answer probability $\tilde p$ over candidate numbers or colors, and report the margin $\Delta=\log\tilde p(v_{\mathrm{new}})-\log\tilde p(v_{\mathrm{old}})$ in nats.
Test results use 128 streams from 16 books under an analysis protocol registered before the split was generated, and a validation split of 16 other books serves all design choices.
The five registered hypotheses of this section hold on the test split after Holm correction, with adjusted $p$-values below 0.002 (\cref{tab:supp_hyp}).

\subsection{Mass Independence}
\label{sec:mass}
Mass independence means that the change a write makes to a slot does not shrink with the content the slot already holds.
Without mass independence, a fact becomes harder to update the more often the fact is repeated.

\noindent\textbf{Analysis.}
The read in \cref{eq:kvm_read} depends only on the direction of $\bm u_j$.
For $\|\bm\delta\|<\|\bm u_j\|$, a write $\bm\delta$ therefore rotates the readout by an angle $\Delta\theta$ with
\begin{equation}
\tan\Delta\theta=\frac{\|\bm\delta_\perp\|}{\|\bm u_j\|+\delta_\parallel}\le\frac{\|\bm\delta\|}{\|\bm u_j\|-\|\bm\delta\|},
\label{eq:dilution}
\end{equation}
where $\delta_\parallel$ and $\bm\delta_\perp$ are the components of $\bm\delta$ along and orthogonal to $\bm u_j$.
When the merged values are aligned, $\|\bm u_j\|$ grows linearly with $M_j$, and a write changes a heavy slot by $O(1/M_j)$ (\cref{fig:mechanism}a).
With equal gates, the readout of a slot after $M$ writes thus follows the running mean $\bm m_M=\bm m_{M-1}+\frac{1}{M}(\bm v_M-\bm m_{M-1})$, whose gain $1/M$ estimates a constant rather than a changing value.

\noindent\textbf{Setup.}
We change only the slot that receives the correction.
The correction is moved to a slot without the old value that holds either little or much accumulated mass, while the written key, value, and gate stay unchanged.
In a second test, we scale the value sum of the receiving slot by 0.25 before the merge.

\begin{figure}[t]
\centering
\includegraphics[width=\linewidth]{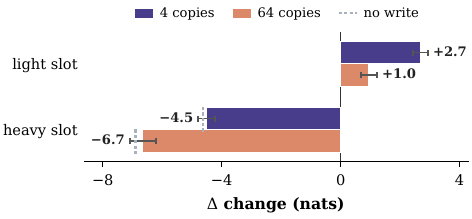}
\caption{\textbf{Interventions on the receiving slot.} Change of the margin $\Delta$ relative to the natural route after four and 64 copies, with 95\% intervals over 16 test books. The dashed line marks the change when the correction is not written. A heavy slot cancels the correction, and a light slot restores it.}
\label{fig:interventions}
\end{figure}

\noindent\textbf{Results.}
Writing the correction into a light instead of a heavy slot raises $\Delta$ by 7.2 nats with four copies and by 7.6 nats with 64 copies, and a correction written into a heavy slot is almost equivalent to no write (\cref{fig:interventions}).
Scaling down the receiving slot raises $\Delta$ by 4.1 nats.
The accumulated mass of the receiving slot therefore decides whether an update takes effect, which makes mass independence a prerequisite for updating.

\noindent\textbf{Routing capture.}
Routing decides which slot receives the correction.
As shown in \cref{fig:valley}, updates succeed least often after four copies, when the correction is most often routed to the slot that holds most of the old value (\cref{fig:mechanism}c).
From one to four copies, the old value concentrates in one slot whose key aligns with the correction.
Further copies move that key away, and the correction escapes to other slots.
Placing the four copies in one block lowers the mass of the heaviest slot to 37\% and raises $\Delta$ by 2.1 nats, and a linear law in the fraction of captured heads predicts the held-out conditions in all 16 test books.

\subsection{Order Sensitivity}
\label{sec:order}
Order sensitivity means that the memory can tell which of several writes to the same key came last, as a stream that revises a value more than once requires.

\noindent\textbf{Analysis.}
Summation is commutative and the memory key carries no rotary channels, so a slot sum ignores the order of its writes (\cref{fig:mechanism}b).
A slot that receives successive values $\bm v^{(1)},\dots,\bm v^{(m)}$ with equal gates reads the direction of $\bm u_0+g\sum_{i}\bm v^{(i)}$, which weights the final value no more than the outdated ones.

\noindent\textbf{Setup.}
We compare one late correction with four successive corrections at the same position.
On validation streams, we also weight the gates of each block by an exponential function of position.

\noindent\textbf{Results.}
Four successive corrections lower Q1 accuracy from 85.9\% to 7.0\%, while color accuracy stays within 10 points.
Recency weighting raises the accuracy after four corrections from 6.3\% to 27.1\% without training.
A write rule therefore needs to record which value came last.

\subsection{Selectivity}
\label{sec:selectivity}
Selectivity means that a write replaces the association it targets and leaves the other associations unchanged.

\noindent\textbf{Analysis.}
A slot that stores sums cannot tell which value belongs to which key.
Two histories that write $\{(\bm a,\bm x),(\bm b,\bm y)\}$ and $\{(\bm a,\bm y),(\bm b,\bm x)\}$ with equal gates produce the same sums, so a rule that acts on the sums cannot replace the value of $\bm a$ in both.
A selective write thus needs a state that keeps the key--value pairing, such as a matrix $\sum_i\bm v_i\bm k_i^{\top}$, for which the two histories differ by $(\bm x-\bm y)(\bm a-\bm b)^{\top}$, or a set of discrete key--value cells.

\noindent\textbf{Setup.}
We make the summed slot mass independent by rescaling its value sum once the mass exceeds a threshold (P-scale) or by a mass-dependent step (adaptive step).

\noindent\textbf{Results.}
Both rules restore single updates and raise the greedy Q1 accuracy after four copies from 4.7\% to more than 98\%.
Both rules also disturb the other facts in the slot, and color accuracy after four corrections drops from 85.9\% to 68.0\% and 65.6\%.
A write that is mass independent but not selective trades one fact for another (\cref{fig:mechanism}d), so selectivity is the third requirement.

\begin{figure}[t]
\centering
\includegraphics{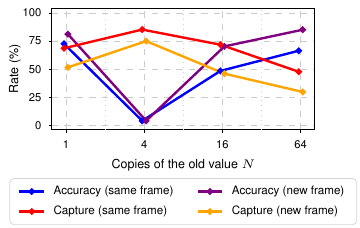}
\caption{\textbf{Update accuracy and capture against the number of copies.} Q1 accuracy of KVM on the test split (blue, purple) and the rate at which the slot of the old value captures the correction on the validation split (red, orange), with the old sentence frame repeated or changed. Accuracy is lowest where capture peaks.}
\label{fig:valley}
\end{figure}

\section{Write Rule Search}
\label{sec:search}

\cref{sec:analysis} shows that an updatable write rule must be mass independent, order sensitive, and selective.
Rescaling the write or weighting the write by recency meets one requirement at the expense of another, so we search over rules that change what a slot stores.
The candidates are more slots, a per-slot delta-rule matrix, and key--value cells with different capacities, match thresholds, eviction rules, and storage formats, and all of them keep the routing and slot keys of the merge-based memory.

\noindent\textbf{Setup.}
We tune each candidate on three windows of each validation book and compare the tuned rules on three other windows of the same books.
Single and serial updates report greedy Q1 accuracy after four copies and after four successive corrections, color reports Q2 candidate accuracy after the serial corrections, and uncorrected facts (Uncorr.) report greedy Q1 accuracy without a correction.
Cells use LRU eviction unless stated otherwise and a match threshold tuned for each candidate, and the delta matrix stores a $d_h\times d_h/2$ state per slot.

\begin{table}[t]
\centering
\footnotesize
\setlength{\tabcolsep}{0pt}
\begin{tabular*}{\linewidth}{@{\extracolsep{\fill}}lrcccc@{}}
\toprule
\multirow{2}{*}{rule} & \multirow{2}{*}{bytes} & \multicolumn{2}{c}{update $\uparrow$} & \multicolumn{2}{c}{retention $\uparrow$}\\
\cmidrule(lr){3-4}\cmidrule(l){5-6}
& & Single & Serial & Color & Uncorr.\\
\midrule
KVM & 516 & 4.2 & 0.7 & 97.9 & 90.6\\
KVM, $2\times$ slots & 1,032 & 6.3 & 2.1 & \textbf{100.0} & 91.7\\
KVM, $4\times$ slots & 2,064 & 7.3 & 0.0 & 99.0 & \textbf{94.3}\\
Delta matrix & 16,644 & 95.8 & 91.7 & 94.8 & 75.0\\
\midrule
Cells, $r{=}2$ & 1,048 & \textbf{99.0} & 93.1 & 90.6 & 50.5\\
Cells, $r{=}4$, mass-evicted & 1,832 & 97.9 & 94.4 & 95.8 & 68.8\\
Cells, $r{=}4$ & 1,828 & \textbf{99.0} & 89.6 & 99.0 & 86.5\\
\quad + INT8/INT4 (\ours) & 804 & \textbf{99.0} & 89.6 & 96.9 & 89.1\\
\quad + full overwrite & 804 & \textbf{99.0} & \textbf{99.3} & 96.9 & 81.8\\
\bottomrule
\end{tabular*}
\caption{\textbf{Write rule search on the validation split.} Accuracies are in \%, and bytes are per slot. Four quantized cells give the best balance of updates and retention.}
\label{tab:search}
\end{table}

\noindent\textbf{Results.}
As shown in \cref{tab:search}, extra slots leave updates below 8\%.
The delta matrix and the cells both restore single and serial updates, but the matrix needs 16,644 bytes per slot and keeps only 75.0\% of the uncorrected facts.
Four quantized cells need 804 bytes and keep 89.1\%.
Smaller cell sets and mass-based eviction discard valid facts, and overwriting the full value on every match trades uncorrected facts for serial updates.
Four cells with a match threshold of 0.7, eviction of the least recently written cell, and INT8/INT4 storage give the best balance.

\section{Cell Cache}
\label{sec:method}

Cell Cache (\ours) keeps the routing and slot keys of a merge-based memory and replaces each value sum $\bm u_j$ with a set $\mathcal C_j$ of at most $r$ cells (\cref{fig:architecture}).
Each cell $c$ holds a unit key $\bm\kappa_c$, a value $\bm u_c\in\mathbb R^{d_h}$, and a last-write time $t_c$.

\noindent\textbf{Write.}
A token routed to slot $j=\pi(t)$ by \cref{eq:kvm_write} updates the slot key by the same sum.
Let $\hat{\bm k}_t=\bm P\bar{\bm k}_t/\|\bm P\bar{\bm k}_t\|$ be the unit key of the token on the non-rotary channels selected by $\bm P$, let $\eta_t=\min(g_t,1)$ be the gain, and let cell $c^\star$ attain the best match $s^\star=\max_{c\in\mathcal C_j}\bm\kappa_c^{\top}\hat{\bm k}_t$.
The cells are updated as
\begin{equation}
\begin{cases}
\bm u_{c^\star}\leftarrow\bm u_{c^\star}+\eta_t(\bm v_t-\bm u_{c^\star}),\ \ t_{c^\star}\leftarrow t, & s^\star\ge\tau,\\[1pt]
\mathcal C_j\leftarrow\mathcal C_j\cup\{(\hat{\bm k}_t,\bm v_t,t)\}, & s^\star<\tau,\ |\mathcal C_j|<r,\\[1pt]
(\bm\kappa_{c'},\bm u_{c'},t_{c'})\leftarrow(\hat{\bm k}_t,\bm v_t,t), & s^\star<\tau,\ |\mathcal C_j|=r,
\end{cases}
\label{eq:c2_write}
\end{equation}
where $c'=\arg\min_{c\in\mathcal C_j}t_c$ is the least recently written cell.
Cells process the tokens of a block in order, and tokens with $g_t=0$ are skipped.

\noindent\textbf{Read.}
With $\hat{\bm q}_t=\bm P\bm q_t/\|\bm P\bm q_t\|$, each slot weights the cells by key similarity at temperature $T$ and returns a value with the slot radius $\rho_j$,
\begin{equation}
a_c=\operatorname*{softmax}_{c\in\mathcal C_j}\!\big(\bm\kappa_c^{\top}\hat{\bm q}_t/T\big),\qquad
\bm w_j=\rho_j\,\frac{\sum_{c\in\mathcal C_j}a_c\bm u_c}{\big\|\sum_{c\in\mathcal C_j}a_c\bm u_c\big\|},
\label{eq:c2_read}
\end{equation}
and attention over the slots and the exact window proceeds as in \cref{eq:kvm_read}.

\noindent\textbf{Design.}
Each part of the cell answers one requirement of \cref{sec:analysis}.
A matched write moves the cell by $\eta_t(\bm v_t-\bm u_{c^\star})$ regardless of $M_j$, so the write is mass independent.
Successive matched writes $\bm v^{(1)},\dots,\bm v^{(m)}$ with a constant gain $\eta$ give
\begin{equation}
\bm u_{c^\star}=(1-\eta)^{m}\bm u^{(0)}+\sum_{i=1}^{m}\eta(1-\eta)^{m-i}\bm v^{(i)},
\label{eq:c2_unroll}
\end{equation}
which gives the final value the largest weight $\eta$, whereas a merged slot weights every value by $1/M_j$.
Writing $\bm x$ and then $\bm y$ differs from the reverse order by $\eta^2(\bm y-\bm x)$, so the cell is order sensitive.
The other cells stay unchanged, and the cell keys keep the pairing that selectivity requires.

\begin{figure}[t]
  \centering
  \includegraphics[width=\linewidth]{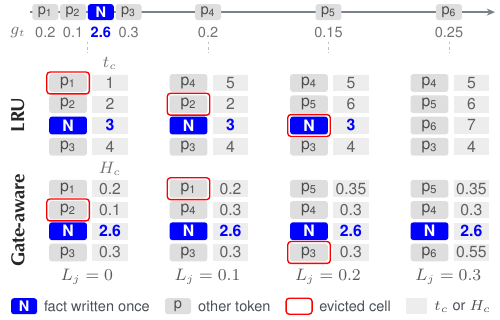}
  \caption{\textbf{Gate-aware eviction in one slot.}
  A stream writes a fact N with a large gate $g_t$ and then tokens with small gates that match no cell.
  LRU evicts the cell with the oldest last-write time $t_c$ and loses N after three writes.
  The gate-aware rule evicts the cell with the lowest priority $H_c$ and raises the slot level $L_j$ to that priority, so N outlives the low-gate tokens.}
  \label{fig:eviction}
\end{figure}

\noindent\textbf{Gate-aware eviction.}
A matched write moves a cell by the gain $\eta_t$, whereas an unmatched write stores the token in full whatever its gate, and LRU evicts a fact written once after at most $r$ unmatched writes to a full slot (\cref{fig:eviction}).
The eviction rule of \cref{eq:c2_write} can be replaced, as in the video variant of \cref{sec:exp_video}, and a gate-aware rule in the style of GreedyDual~\cite{cao1997cost} lets the gate $g_t$ of the host decide which cell leaves.
Each cell keeps a priority $H_c$ and each slot a level $L_j$.
A new cell receives $H_c=L_j+\gamma_t$ with $\gamma_t=\min(g_t,g_{\max})$, a matched write sets $H_{c^\star}\leftarrow\max(H_{c^\star},L_j+\gamma_t)$, and a full slot evicts $c'=\arg\min_{c}H_c$ and raises $L_j$ to $H_{c'}$.
A cell written with $\gamma$ among tokens with $\gamma_t\le\bar\gamma$ then survives at least $\gamma/\bar\gamma-1$ evictions, while the rising level lets every cell age (\cref{sec:supp_evict}).
With $g_{\max}=4$ and FP16 priorities, the rule adds 10 bytes per slot.

\noindent\textbf{Settings.}
We insert \ours into the frozen KVM-350M without training, and each slot starts with one cell from the token that created the slot.
We use $r=4$, $\tau=0.7$, and $T=0.1$.
Keys are stored in INT8 and values in INT4 with FP16 scales, so a cell takes 136 bytes and a slot 804 bytes, compared with 516 bytes in KVM.
\ours replaces the memory of 17 heads selected on validation streams by their attention to the slots of the corrected fact, and the other heads keep the original memory.
\cref{sec:exp_video} describes the instantiation for streaming video.

\section{Experiments}
\label{sec:experiments}

We evaluate \ours on two frozen hosts, KVM-350M for text, whose merge-based memory is trained with the model, and Qwen2.5-VL-7B for streaming video, whose merge-based memory is attached without training.
In each host, \ours and every baseline replace only the memory, and the methods, endpoints, and tests were registered before the test runs (\cref{sec:supp_text,sec:supp_video}).
On both hosts, \ours restores the updates that merge-based memories miss and keeps the unchanged facts.

\subsection{Language Memory}
\label{sec:exp_text}
\begin{figure*}[t]
  \centering
  \includegraphics[width=\linewidth]{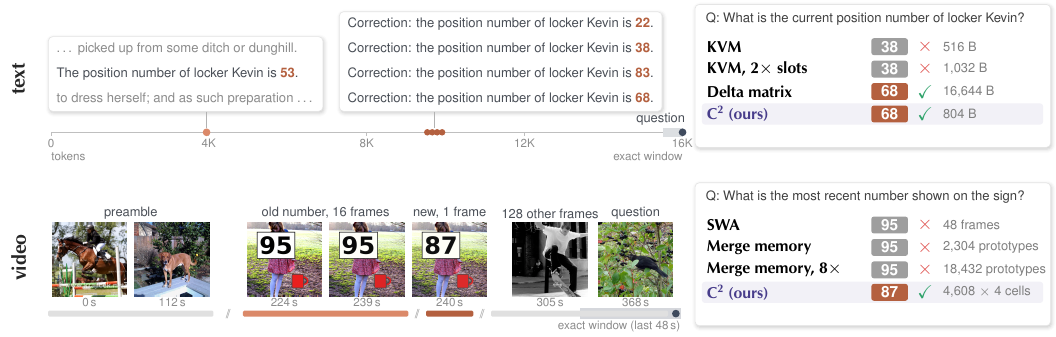}
  \caption{\textbf{Answers on text and video streams.}
  Text: a held-out book stream (Dickens, \emph{Dombey and Son}) of 16,384 tokens with one fact and four corrections, all outside the exact window.
  KVM with one or two times the slots returns an intermediate value, and \ours returns the final value with 804 bytes per slot.
  Video: a validation stream at 1\,fps in which the sign shows the new number for one frame, 128\,s before the question.
  On these two conditions, \ours answers 98.4\% and 96.9\% of the questions, whereas KVM answers 16.4\% and the merge memory 18.8\%.}
  \label{fig:qualitative}
\end{figure*}

\noindent\textbf{Setup.}
We use the test split of \cref{sec:analysis} and the four accuracies of \cref{sec:search}, scored as in \cref{sec:supp_method}, and $\Delta$NLL is the change in prose negative log-likelihood per token.
The baselines are KVM with one or two times the slots, the rescaled writes of \cref{sec:selectivity} and P-both, which also moves the correction to a light slot, a per-slot delta-rule matrix, cells without quantization, and the merge rules of ZSMerge~\cite{liu2025zsmerge}, CaM~\cite{zhang2024cam}, and D2O~\cite{wan2024d2o} applied to the slots of KVM.

\begin{table}[t]
\centering
\footnotesize
\setlength{\tabcolsep}{0pt}
\begin{tabular*}{\linewidth}{@{\extracolsep{\fill}}lrccccc@{}}
\toprule
\multirow{2}{*}{method} & \multirow{2}{*}{bytes} & \multicolumn{2}{c}{update $\uparrow$} & \multicolumn{2}{c}{retention $\uparrow$} & $\Delta$NLL $\downarrow$\\
\cmidrule(lr){3-4}\cmidrule(lr){5-6}
& & Single & Serial & Color & Uncorr. & ($\times10^{-3}$)\\
\midrule
KVM & 516 & 4.7 & 7.0 & 85.9 & 99.4 & 0\\
KVM, $2\times$ slots & 1,032 & 3.5 & 2.3 & 91.4 & \textbf{99.8} & 3\\
\midrule
P-scale & 520 & \underline{99.2} & 46.1 & 68.0 & 96.9 & 8\\
Adaptive step & 520 & 98.4 & 43.0 & 65.6 & 82.8 & 13\\
P-both & 520 & 98.4 & 43.8 & 76.6 & 97.9 & 6\\
\midrule
ZSMerge~\cite{liu2025zsmerge} & 520 & 7.8 & 35.9 & 25.0 & 54.9 & 2,055\\
CaM~\cite{zhang2024cam} & 524 & 0.0 & 6.3 & 18.8 & 7.2 & 42\\
D2O~\cite{wan2024d2o} & 516 & 0.0 & 6.3 & 15.6 & 6.4 & 133\\
\midrule
Delta matrix & 16,644 & \textbf{99.6} & \textbf{96.9} & 91.4 & 99.2 & 3\\
Cells, BF16 & 1,828 & 97.7 & \textbf{96.9} & \underline{95.3} & \underline{99.6} & 3\\
\ours & 804 & \textbf{99.6} & \underline{95.3} & \textbf{96.1} & 99.0 & 3\\
\ours, gate-aware & 814 & 98.8 & 94.5 & \textbf{96.1} & 99.2 & 3\\
\midrule
$\Delta_{\mathrm{KVM}}$ of \ours & & \up{94.9} & \up{88.3} & \up{10.2} & \nc{$-$0.4} & \nc{+3}\\
\bottomrule
\end{tabular*}
\caption{\textbf{Results on the text test split.} Accuracies are in \%, $\Delta$NLL is in $10^{-3}$ nats per token, and bytes are per slot. \ours restores both kinds of update and keeps the other facts at 804 bytes per slot.}
\label{tab:text}
\end{table}

\noindent\textbf{Results.}
As shown in \cref{tab:text}, \ours restores both single and serial updates and raises serial accuracy from 7.0\% to 95.3\% (\cref{fig:qualitative}).
\ours also keeps the other facts and the prose loss of KVM.
Rescaled writes restore only single updates, and the merge rules of ZSMerge, CaM, and D2O do not restore updates.
Unquantized cells perform on par with \ours, and the delta matrix matches \ours at 20 times the memory per slot.

\noindent\textbf{Standard benchmarks.}
We follow the evaluation of KVM~\cite{goldstein2026kvm} on six short-context tasks, the RULER suite at 4K tokens~\cite{hsieh2024ruler}, the few-shot subset of LongBench~\cite{bai2024longbench}, and 32K-token chapters of TextbookChapters~\cite{chevalier2024tutors}.
\ours matches KVM exactly on short inputs, which never reach the memory, and raises the RULER average from 33.7\% to 34.1\% (\cref{tab:standard}).
On long chapters, the loss stays within 0.2\% of KVM, and within 0.04\% with gate-aware eviction (\cref{fig:textbook}).

\begin{figure}[t]
\centering
\includegraphics[width=\linewidth]{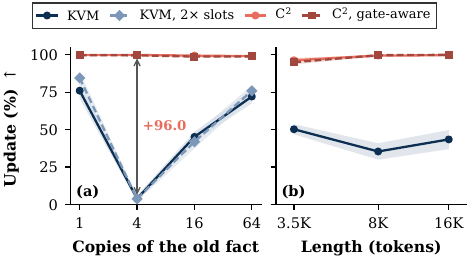}
\caption{\textbf{Update accuracy on held-out books.} Candidate accuracy in \% over 16 books with 95\% bootstrap intervals, (a) by the number of copies of the old fact for three templates at 3,584 tokens and (b) by stream length for the locker template. \ours updates nearly every fact in both settings, whereas KVM drops to 4\% after four copies even with twice the slots.}
\label{fig:long}
\end{figure}

\noindent\textbf{Generalization.}
We repeat the evaluation on 16 further books with two more templates for the fact, streams of up to 16K tokens, and two KVM checkpoints whose number of slots grows with the stream.
As shown in \cref{tab:general,fig:long}, \ours updates nearly every fact for every template, number of copies, and length, and improves both growing-state checkpoints without changes to the method.
KVM drops to 4\% after four copies even with twice the slots, as in the valley of \cref{fig:valley}.

\begin{table}[t]
\centering
\footnotesize
\setlength{\tabcolsep}{0pt}
\begin{tabular*}{\linewidth}{@{\extracolsep{\fill}}lccc@{}}
\toprule
\multirow{2}{*}{setting} & \multicolumn{3}{c}{update accuracy (\%) $\uparrow$}\\
\cmidrule(l){2-4}
& KVM & \ours & gate-aware\\
\midrule
Locker & 49.7 & \textbf{99.0} & 98.5\\
Room & 49.8 & \textbf{100.0} & 99.8\\
Magic & 35.1 & \textbf{99.6} & 99.1\\
\midrule
KVM-sqrt16 & 30.2 & \textbf{62.2} & 62.0\\
KVM-sat-SWA256 & 59.5 & 80.5 & \textbf{81.4}\\
\bottomrule
\end{tabular*}
\caption{\textbf{Generalization on held-out books.} Candidate accuracy in \% over 16 books, for three templates at 3,584 tokens and two growing-state checkpoints, where KVM denotes each checkpoint. \ours updates facts in every setting.}
\label{tab:general}
\end{table}

\subsection{Streaming Video}
\label{sec:exp_video}

\noindent\textbf{Setup.}
We attach \ours to the far memory of a frozen Qwen2.5-VL-7B~\cite{bai2025qwen25vl} that reads a video at 1\,fps with 128 tokens per frame.
The most recent 48 frames stay in an exact window, and older tokens enter a prototype memory.
The video variant of \ours holds 4,608 prototypes with four cells each, overwrites the cell whose key matches the token, and otherwise replaces the least frequently written cell (\cref{sec:supp_memories}).
We compare with the exact window alone (SWA), a summed memory of 2,304 prototypes that merges tokens by count-weighted clustering as in Flash-VStream~\cite{zhang2024flashvstream} and ProtoKV (merge memory), the same memory with as many prototypes as \ours has cells (wide merge memory), and ProtoKV~\cite{minh2026protokv} with a step of 0.05 and with direct overwrite.

\noindent\textbf{Benchmarks.}
Synthetic held-out streams contain controlled state changes far from the question, and we report the accuracy on changed facts (update), on unchanged facts (retention), and on changes inside the exact window (near).
On RTV-Bench~\cite{xun2025rtvbench}, we keep the 824 questions whose answer differs from the previous answer at least 48\,s earlier and whose video decodes (\cref{sec:supp_rtv}), and report the accuracy and the rate of the outdated answer (outdated).

\begin{table}[t]
\centering
\footnotesize
\setlength{\tabcolsep}{0pt}
\begin{tabular*}{\linewidth}{@{\extracolsep{\fill}}lccccc@{}}
\toprule
\multirow{2}{*}{method} & \multicolumn{3}{c}{Synthetic} & \multicolumn{2}{c}{RTV-Bench}\\
\cmidrule(lr){2-4}\cmidrule(lr){5-6}
& update $\uparrow$ & retention $\uparrow$ & near $\uparrow$ & acc. $\uparrow$ & outdated $\downarrow$\\
\midrule
\nc{SWA} & \nc{27.9} & \nc{20.3} & \nc{96.9} & \nc{44.5} & \nc{29.7}\\
\midrule
Merge memory & 21.9 & 43.8 & \underline{64.1} & 36.5 & \underline{32.5}\\
Merge memory, $8\times$ & 19.0 & \textbf{98.4} & \textbf{92.2} & \underline{37.0} & 34.1\\
ProtoKV, $\alpha=0.05$ & 35.7 & \textbf{98.4} & 32.8 & -- & --\\
ProtoKV, $\alpha=1$ & \underline{70.3} & 71.9 & 21.9 & -- & --\\
\ours & \textbf{97.4} & \underline{96.9} & \textbf{92.2} & \textbf{42.0} & \textbf{32.3}\\
\midrule
$\Delta_{\mathrm{merge}}$ of \ours & \up{75.5} & \up{53.1} & \up{28.1} & \up{5.5} & \dn{0.2}\\
\bottomrule
\end{tabular*}
\caption{\textbf{Results on held-out video streams.} Accuracies and the rate of the outdated answer are in \% over 64 synthetic families and 824 RTV-Bench questions. SWA keeps no far memory and serves as a reference, and bold marks the best method with a far memory. \ours updates facts and keeps the unchanged ones. The two ProtoKV steps are evaluated on the synthetic streams.}
\label{tab:video}
\end{table}

\noindent\textbf{Results.}
As shown in \cref{tab:video}, \ours raises the update accuracy on synthetic streams from 21.9\% to 97.4\% over the merge memory and keeps the unchanged facts.
ProtoKV with a small step keeps the unchanged facts but misses most updates, and direct overwrite trades retention for updates.
On RTV-Bench, where the merge memories share the prototype routing of ProtoKV, \ours raises the accuracy over the merge memory by 5.5 points, 95\% CI [1.9, 9.1], and over the wide merge memory by 5.0 points [2.0, 7.9].

\subsection{Memory Budget}
\label{sec:budget}

We test whether the gain of \ours comes from extra memory.
On text, twice and four times the slots of KVM leave serial accuracy below 3\% (\cref{tab:search,tab:text}), whereas \ours reaches 95.3\% with 1.56 times the memory per slot.
On video, the wide merge memory reads as many positions as \ours but updates only 19.0\% of the facts, against 97.4\% for \ours (\cref{tab:video}).
The gain of \ours therefore comes from the write rule rather than from the amount of memory.

\subsection{Design Choices and Cost}
\label{sec:design}

\noindent\textbf{Match threshold.}
On validation streams, $\tau=0.7$ gives the highest update accuracy of 98.6\%, and retention stays at 97--100\% for every threshold (\cref{tab:tau}).

\noindent\textbf{Quantization.}
Storing keys in INT8 and values in INT4 halves the memory of the cells from 1,828 to 804 bytes per slot at similar accuracy (\cref{tab:text}).

\noindent\textbf{Replaced heads.}
On validation streams, the 17 selected heads give a higher serial accuracy and a four- to sixfold smaller prose NLL change than all 192 heads (\cref{tab:heads}).

\noindent\textbf{Eviction.}
On validation videos, evicting the least frequently written cell instead of the least recently written cell raises the update accuracy from 94.8\% to 96.9\%.
On NIAH-S2 at 8K tokens, LRU evicts 46.4\% of the needle digits in the samples that only KVM answers, and protecting the cells of the needle recovers 86.2\% of these answers (\cref{fig:trace}).
On 500 new samples of the same task, the gate-aware rule of \cref{sec:method} reaches 78.2\%, above the 67.4\% of KVM, and keeps the accuracies of \cref{tab:text} within 0.8 points (\cref{tab:gate}).

\noindent\textbf{Cost.}
On validation videos, one stream takes 381\,s with \ours, 396\,s with the merge memory, and 1,212\,s with the wide merge memory, including decoding and the host model.

\section{Conclusion}
\label{sec:conclusion}

Merging tokens into a fixed set of slots keeps compressed memory affordable, but the same merge keeps outdated values in place.
We analyze the write of merge-based memories and identify mass independence, order sensitivity, and selectivity as three properties that an update requires.
Normalized summation lacks all three, so a correction to a repeated fact barely changes the readout.
Building on these properties, we propose Cell Cache (\ours), which splits each slot into a few key--value cells and overwrites only the cell whose key matches a write.
On frozen text and video models, \ours restores updates and keeps the unchanged facts, whereas extra slots leave the outdated values in place and larger write steps disturb the other facts.
The write rule, rather than the memory capacity, thus decides whether a compressed memory stays current.

{
    \small
    \bibliographystyle{ieeenat_fullname}
    \bibliography{main}
}

\clearpage
\setcounter{page}{1}
\renewcommand{\thepage}{S\arabic{page}}
\maketitlesupplementary
\setcounter{section}{0}
\renewcommand{\thesection}{\Alph{section}}
\setcounter{equation}{0}
\renewcommand{\theequation}{S\arabic{equation}}
\setcounter{proposition}{0}
\setcounter{table}{0}
\renewcommand{\thetable}{S\arabic{table}}
\setcounter{figure}{0}
\renewcommand{\thefigure}{S\arabic{figure}}
\renewcommand{\qedsymbol}{}
\renewcommand{\theHsection}{supp.\Alph{section}}

\etocdepthtag.toc{mtsupp}
\etocsettagdepth{mtmain}{none}
\etocsettagdepth{mtsupp}{subsection}
\etocsettocstyle{\section*{Contents}\vspace{-2pt}}{\vspace{6pt}}
\etocsetstyle{section}
  {}
  {\addvspace{6pt}}
  {\noindent\textbf{\etocnumber\hskip 1em\etocname}\hfill\textbf{\etocthepage}\par}
  {}
\etocsetstyle{subsection}
  {}
  {}
  {\noindent\hangindent=3.6em\hangafter=1\rightskip=1.6em\parfillskip=-1.6em\relax
   \hspace*{1.2em}\etocnumber\hskip 1em\etocname\nobreak
   \leaders\hbox to 0.75em{\hss.\hss}\hfill\nobreak
   \hbox to 1.6em{\hfil\etocthepage}\par}
  {}
\tableofcontents

\section{Derivations and Proofs}
\label{sec:supp_proofs}

This section states the properties of \cref{sec:analysis} and the cell write of \cref{sec:method} as propositions and proves them.
The notation follows \cref{sec:background}, and $\hat{\bm u}=\bm u/\|\bm u\|$ denotes the direction of a nonzero vector $\bm u$.

\subsection{Dilution under Normalization}
\label{sec:supp_dilution}

\begin{proposition}[Dilution]
\label{prop:dilution}
Let $\bm w(\bm u)=\rho\,\hat{\bm u}$, and let a write $\bm\delta$ satisfy $\|\bm\delta\|<\|\bm u\|$.
With $\delta_\parallel=\hat{\bm u}^{\top}\bm\delta$ and $\bm\delta_\perp=\bm\delta-\delta_\parallel\hat{\bm u}$, the write rotates the readout by an angle $\Delta\theta\in[0,\pi/2)$ with
\begin{equation}
\begin{aligned}
\tan\Delta\theta&=\frac{\|\bm\delta_\perp\|}{\|\bm u\|+\delta_\parallel},\\
\big\|\bm w(\bm u+\bm\delta)-\bm w(\bm u)\big\|&\le\frac{\rho\,\|\bm\delta\|}{\|\bm u\|-\|\bm\delta\|}.
\end{aligned}
\label{eq:supp_dilution}
\end{equation}
\end{proposition}

\begin{proof}
The sum decomposes into orthogonal terms, $\bm u+\bm\delta=(\|\bm u\|+\delta_\parallel)\,\hat{\bm u}+\bm\delta_\perp$.
The first coefficient satisfies $\|\bm u\|+\delta_\parallel\ge\|\bm u\|-\|\bm\delta\|>0$, so the angle between $\bm u$ and $\bm u+\bm\delta$ lies in $[0,\pi/2)$ and has the stated tangent.
The two readouts have norm $\rho$ and enclose the angle $\Delta\theta$, so the readout moves by $2\rho\sin(\Delta\theta/2)\le\rho\,\Delta\theta\le\rho\tan\Delta\theta$.
The bound follows from $\|\bm\delta_\perp\|\le\|\bm\delta\|$ and $\|\bm u\|+\delta_\parallel\ge\|\bm u\|-\|\bm\delta\|$.
\end{proof}

\noindent\textbf{Growth of the slot sum.}
Let a slot hold $\bm u=\sum_{i=1}^{M}g_i\bm v_i$ with $\|g_i\bm v_i\|\ge\nu$, and let $\gamma=\|\bm u\|/\sum_i\|g_i\bm v_i\|$ be the mean resultant length of the merged values.
Then $\|\bm u\|\ge\gamma M\nu$, and a write of bounded norm moves the readout by $O(1/M)$ whenever $\gamma$ stays bounded away from zero.
Repeated copies of one fact merge values with similar directions and a large $\gamma$, which is the regime of \cref{sec:mass}.

\noindent\textbf{Routing key.}
LayerNorm removes the mean and the scale of the slot key before the affine map, so $\mathrm{LN}(\bm k_j)$ depends only on the direction of the centered key $\bm C\bm k_j$, where $\bm C$ subtracts the mean over the channels.
A write $g_t\bar{\bm k}_t$ rotates the centered key by an angle that obeys \cref{prop:dilution} with $\bm u=\bm C\bm k_j$ and $\bm\delta=g_t\bm C\bar{\bm k}_t$, so the routing key of a heavy slot also changes by $O(1/M_j)$.

\begin{figure}[t]
\centering
\includegraphics[width=\linewidth]{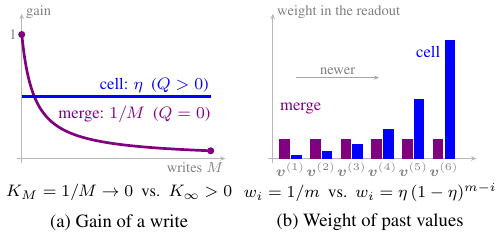}
\caption{\textbf{Gain and weight of a write.} A merged slot (purple) treats the stored value as constant, so its gain falls as $1/M$ and all past values keep equal weight, whereas a cell (blue) keeps a constant gain and favors the newest value ($\eta=0.5$).}
\label{fig:supp_gain}
\end{figure}

\noindent\textbf{Running mean and Kalman gain.}
With equal gates $g$, the value sum is $\bm u_M=gM\bm m_M$ with $\bm m_M=\bm m_{M-1}+\frac{1}{M}(\bm v_M-\bm m_{M-1})$, so the readout points along the running mean of the merged values.
This recursion is the Kalman filter~\cite{kalman1960new} of a constant state $\bm x$ observed as $\bm v_i=\bm x+\bm e_i$ with independent noise of variance $R$ under a flat prior, for which the gain after $M$ observations is $1/M$.
A state that drifts with a process noise of variance $Q>0$ instead has the steady-state gain
\begin{equation}
K_\infty=\frac{S}{S+R},\qquad S=\tfrac{1}{2}\big(Q+\sqrt{Q^2+4QR}\big),
\label{eq:supp_kalman}
\end{equation}
which stays positive as $M$ grows.
A merged slot thus corresponds to $Q=0$, the assumption that a stored value never changes, and the constant gain $\eta$ of a cell corresponds to $Q>0$ (\cref{fig:supp_gain}).

\subsection{Order Invariance}
\label{sec:supp_order}

\begin{proposition}[Order invariance]
\label{prop:order}
Fix the representations $(\bar{\bm k}_t,\bm v_t,g_t)$ of a set of writes and their slot assignments $\pi(t)$.
The state $(\bm k_j,\bm u_j)$ of every slot, and hence the read of every slot, does not depend on the order of the writes.
\end{proposition}

\begin{proof}
By \cref{eq:kvm_write}, $\bm k_j=\bm k_j^{(0)}+\sum_{t:\pi(t)=j}g_t\bar{\bm k}_t$ and $\bm u_j=\bm u_j^{(0)}+\sum_{t:\pi(t)=j}g_t\bm v_t$.
Both sums run over a set, and vector addition is commutative and associative.
The read in \cref{eq:kvm_read} depends on $(\bm k_j,\bm u_j,\rho_j)$ alone.
\end{proof}

KVM routes all tokens of an overflow block against the same state, so the assignments within a block do not depend on the order either, and \cref{prop:order} holds exactly within a block.
Across blocks, the order can change later assignments through the updated slot keys, but not the weight of a merged value.
For successive values $\bm v^{(1)},\dots,\bm v^{(m)}$ of one key with equal gates in one slot, $\bm u_j=\bm u_j^{(0)}+g\sum_{i=1}^{m}\bm v^{(i)}$, and the final value carries the same weight as each outdated value.
The memory key carries no rotary channels, so the position of a write enters $\bar{\bm k}_t$ only through the contextual representation.
Weighting the gates of a block by an increasing function of position breaks the symmetry within the block, which is the recency weighting of \cref{sec:order}.

\subsection{Pairing Non-Identifiability}
\label{sec:supp_pairing}

\begin{proposition}[Pairing]
\label{prop:pairing}
Let $\bm x\neq\bm y$, and let two histories write $\{(\bm a,\bm x),(\bm b,\bm y)\}$ and $\{(\bm a,\bm y),(\bm b,\bm x)\}$ with equal gates $g$ into one slot with the same prior state.
Every write rule that maps the slot sums $(\bm k_j,\bm u_j)$ and an incoming pair $(\bm a,\bm z)$ to a new state returns the same state after both histories, whereas a selective replacement of the value of $\bm a$ requires different value sums.
\end{proposition}

\begin{proof}
Both histories give $\bm k_j=\bm k_j^{(0)}+g(\bm a+\bm b)$ and $\bm u_j=\bm u_j^{(0)}+g(\bm x+\bm y)$, so any function of these sums and of $(\bm a,\bm z)$ returns the same state.
A selective replacement must yield the sums of $\{(\bm a,\bm z),(\bm b,\bm y)\}$ after the first history and of $\{(\bm a,\bm z),(\bm b,\bm x)\}$ after the second, and the two value sums differ by $g(\bm y-\bm x)\neq\bm 0$.
\end{proof}

\begin{figure}[t]
\centering
\includegraphics[width=\linewidth]{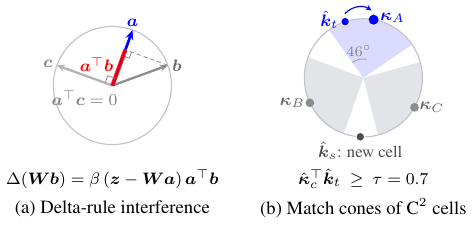}
\caption{\textbf{Interference and match cones.} A delta-rule write of $\bm a$ disturbs the read of every key $\bm b$ in proportion to $\bm a^{\top}\bm b$, whereas a matched write changes only the cell whose $46^\circ$ cone contains its key ($\tau=0.7$).}
\label{fig:supp_cones}
\end{figure}

A matrix state $\bm W=\sum_i\bm v_i\bm k_i^{\top}$ keeps the pairing, since the two histories give $\bm W_1-\bm W_2=(\bm x-\bm y)(\bm a-\bm b)^{\top}$, which is nonzero for $\bm a\neq\bm b$.
A delta-rule write $\bm W\leftarrow\bm W+\beta(\bm z-\bm W\bm a)\bm a^{\top}$ with a unit key $\bm a$ changes the read of $\bm b$ by $\beta(\bm z-\bm W\bm a)\,\bm a^{\top}\bm b$, so the write leaves $\bm b$ unchanged only for orthogonal keys or when $\bm a$ and $\bm b$ are stored in separate matrices (\cref{fig:supp_cones}a).
Discrete cells keep the pairing explicitly, since a matched write changes only the cell whose key passes the threshold.
Within the capacity of a slot, a cell with key $\bm\kappa_c$ therefore changes only under writes whose unit keys satisfy $\bm\kappa_c^{\top}\hat{\bm k}\ge\tau$, and a write that passes the threshold of no cell occupies a new cell (\cref{fig:supp_cones}b).

\subsection{Cell Write}
\label{sec:supp_cell}

\begin{proposition}[Cell write]
\label{prop:cell}
Consider the matched case of \cref{eq:c2_write}.
(i) The matched cell changes by $\eta_t(\bm v_t-\bm u_{c^\star})$, independently of the slot mass $M_j$, and every other cell stays unchanged.
(ii) Matched writes $\bm v^{(1)},\dots,\bm v^{(m)}$ with gains $\eta_1,\dots,\eta_m$ give
\begin{equation}
\bm u_{c^\star}^{(m)}=\prod_{i=1}^{m}(1-\eta_i)\,\bm u^{(0)}+\sum_{i=1}^{m}\eta_i\!\prod_{k=i+1}^{m}(1-\eta_k)\,\bm v^{(i)}.
\label{eq:supp_unroll}
\end{equation}
(iii) For a constant gain $\eta$, writing $\bm x$ and then $\bm y$ differs from the reverse order by $\eta^2(\bm y-\bm x)$.
\end{proposition}

\begin{proof}
(i) The first case of \cref{eq:c2_write} involves only $\bm u_{c^\star}$, $\bm v_t$, and $\eta_t$, and leaves the other cells untouched.
(ii) The expression holds for $m=1$, and substituting the expression for $m-1$ into $\bm u_{c^\star}^{(m)}=(1-\eta_m)\,\bm u_{c^\star}^{(m-1)}+\eta_m\bm v^{(m)}$ gives the expression for $m$.
(iii) The two orders give $(1-\eta)^2\bm u^{(0)}+\eta(1-\eta)\bm x+\eta\bm y$ and $(1-\eta)^2\bm u^{(0)}+\eta(1-\eta)\bm y+\eta\bm x$, whose difference is $\eta^2(\bm y-\bm x)$.
\end{proof}

With $\eta_t=\min(g_t,1)$, the final value receives the weight $\eta_m$, and a write with $g_t\ge1$ replaces the value.
For a constant gain $\eta$, the value written $i$ writes before the last one has the weight $\eta(1-\eta)^{i}$, which decays geometrically (\cref{fig:supp_gain}b).
A merged slot instead gives the value $\bm v^{(i)}$ the weight $g_i/\sum_k g_k$, which shrinks as the slot grows.
The INT8 and INT4 storage rounds the cell after every write, and (i)--(iii) hold exactly up to this rounding.

\subsection{Gate-Aware Eviction}
\label{sec:supp_evict}

\begin{proposition}[Gate-aware eviction]
\label{prop:evict}
Consider the gate-aware rule of \cref{sec:method} in a slot with $r\ge2$ cells, in which every cell other than a cell $c$ is written with $\gamma_t\le\bar\gamma$.
(i) The level $L_j$ never decreases.
(ii) Each eviction raises $L_j$ by at most $\bar\gamma$.
(iii) A cell $c$ created with $\gamma$ survives at least $\gamma/\bar\gamma-1$ evictions.
\end{proposition}

\begin{proof}
(i) A new cell receives $L_j+\gamma_t\ge L_j$, a matched write keeps $H_{c^\star}\ge L_j+\gamma_t$, and an eviction sets $L_j$ to the lowest priority of the slot, so every priority stays at least $L_j$.
An eviction therefore sets $L_j$ to a value of at least its previous value.
(ii) With $r\ge2$, a full slot holds a cell other than $c$, whose priority is at most the level at its last write plus $\bar\gamma$, and hence at most $L_j+\bar\gamma$ by (i).
The lowest priority, which becomes the new level, is thus at most $L_j+\bar\gamma$.
(iii) Let $L_0$ be the level when $c$ is created, so that $H_c\ge L_0+\gamma$.
By the argument of (ii), $c$ can attain the lowest priority only when the level before the eviction satisfies $L_j+\bar\gamma\ge L_0+\gamma$.
By (ii), reaching this level from $L_0$ takes at least $(\gamma-\bar\gamma)/\bar\gamma=\gamma/\bar\gamma-1$ evictions.
\end{proof}

\begin{figure}[t]
\centering
\includegraphics[width=\linewidth]{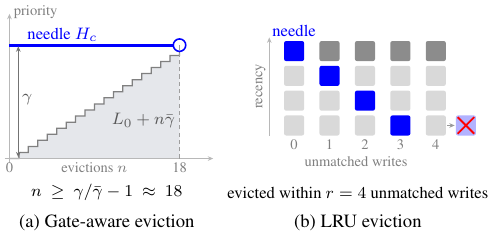}
\caption{\textbf{Gate-aware eviction against LRU.} A needle with a large gate stays above the rising level for at least 18 evictions, whereas LRU evicts it after four unmatched writes.}
\label{fig:supp_level}
\end{figure}

Under LRU, a cell that receives no matched write is evicted after at most $r$ unmatched writes to its full slot, whatever its gate.
On NIAH-S2 at 8K tokens, the median gate is 2.56 for the needle and 0.137 for the prose tokens that open a new cell.
For illustration, a needle cell with $\gamma=2.56$ survives at least 18 evictions when every other write has $\gamma_t\le0.137$, whereas LRU evicts the same cell after at most four unmatched writes (\cref{fig:supp_level}).
The FP16 priorities round $H_c$ and $L_j$ after every write, and (i)--(iii) hold exactly up to this rounding.

\subsection{Routing Capture}
\label{sec:supp_capture}

In each of the 17 relevant heads $h$, let $g_c$ be the gate of the correction number and $m_{\mathrm{old}}$ the gate mass of the earlier copies of the old number in the slot that receives the correction.
The correction is captured when $g_c>0$ and $m_{\mathrm{old}}>0$, and the dilution ratio is $\varrho_h=m_{\mathrm{old}}/g_c$.
The slot sum weights the old value by $m_{\mathrm{old}}$ and the correction by $g_c$, so in a slot that holds only the two values with equal norms, a captured correction with $\varrho_h>1$ leaves the readout closer to the old value than to the correction.
Let $R$ be the fraction of relevant heads that capture the correction with $\varrho_h>1$.
The margin then follows the linear law
\begin{equation}
\Delta=b-\beta R,
\label{eq:supp_law}
\end{equation}
with $b=2.53$ and $\beta=6.39$ fitted on eight validation conditions ($N\in\{1,4,16,64\}$, repeated or changed frame, $R^2=0.87$) and frozen before the test run.
On the 20 test conditions, the law gives a lower squared error than each of three baselines, an interpolation in $N$, a capture rate without the dilution ratio, and a constant, in all 16 test books (exact sign test, $p=1.5\times10^{-5}$).

\section{Implementation}
\label{sec:supp_impl}

\subsection{Hosts}
\label{sec:supp_hosts}

\noindent\textbf{Text.}
KVM-350M has 24 layers with 8 heads each, a hidden width of 1,024, and a head dimension $d_h=128$, of which 64 channels carry rotary embeddings.
Each head keeps 256 slots, including one sink slot, merges tokens in blocks of 256, and attends exactly to the two most recent blocks.
The projection $\bm P$ of \cref{sec:method} selects the 64 non-rotary channels, and all runs use BF16 weights on NVIDIA A800 GPUs.

\noindent\textbf{Head selection.}
We score each head by the attention of the answer query to the slots of the old value and of the correction, on traces of 48 validation streams.
The 16 highest-scoring heads on the odd books and on the even books form a union of 17 heads with flattened indices $8\ell+h$ of 50, 52, 65, 66, 73, 77, 81, 89, 90, 92, 100, 112, 122, 146, 148, 153, and 172, and the test split reuses these heads without reselection.

\noindent\textbf{Video.}
The frozen Qwen2.5-VL-7B-Instruct reads frames at 1\,fps, letterboxed to 448$\times$224 pixels with 128 visual tokens per frame.
The exact window keeps 48 frames, the far memory offers 18,432 readable positions, and every memory assigns tokens to prototypes by key cosine and a spatial cost, as in ProtoKV~\cite{minh2026protokv}.

\subsection{Memories}
\label{sec:supp_memories}

\noindent\textbf{Cells.}
The tokens that leave the exact window together are routed once against the slot keys, and each slot then writes its tokens in stream order.
A matched write keeps the cell key, a token with $g_t=0$ writes no cell, and each slot starts with one cell from the token that created the slot.
Keys use symmetric INT8 codes and values symmetric INT4 codes with one FP16 scale per vector, and a cell is quantized after every write (\cref{tab:supp_bytes}).
The gate-aware rule adds an FP16 priority per cell and an FP16 level per slot, and breaks ties in favor of evicting the older cell.

\begin{table}[t]
\centering
\footnotesize
\setlength{\tabcolsep}{0pt}
\begin{tabular*}{\linewidth}{@{\extracolsep{\fill}}lrrrr@{}}
\toprule
memory & slot key & content & scalars & total\\
\midrule
KVM & 256 & 256 & 4 & 516\\
KVM, $2\times$ slots & 512 & 512 & 8 & 1,032\\
\midrule
P-scale, adaptive step, P-both & 256 & 256 & 8 & 520\\
\midrule
ZSMerge & 256 & 256 & 8 & 520\\
CaM & 256 & 256 & 12 & 524\\
D2O & 256 & 256 & 4 & 516\\
\midrule
Delta matrix & 256 & 16,384 & 4 & 16,644\\
Cells, BF16 & 256 & $4\times392$ & 4 & 1,828\\
\ours & 256 & $4\times136$ & 4 & 804\\
\ours, gate-aware & 256 & $4\times136$ & 14 & 814\\
\bottomrule
\end{tabular*}
\caption{\textbf{Storage per slot of the text memories.} Bytes for one slot of one head, and the row with twice the slots counts both slots. The content is a BF16 value sum, a BF16 matrix of $128\times64$, or four cells, and the scalars are the FP32 radius plus any FP32 mass or count and the FP16 priorities and level of the gate-aware rule. A quantized cell holds an INT8 key (64), an INT4 value (64), two FP16 scales (4), and an INT32 time (4).}
\label{tab:supp_bytes}
\end{table}

\noindent\textbf{Text baselines.}
The rescaled writes update a slot once per block as $\bm u_j\leftarrow\big(\prod_t s_t\big)\bm u_j+\sum_t g_t\bm v_t$, where P-scale sets $s_t=0.5$ when the accumulated gate mass $M$ of the slot exceeds 8, and adaptive step sets $s_t=[1+(1/c-1)M/\tau_m]^{-1}$ with $c=0.5$ and $\tau_m=8$.
P-addr moves a token whose natural slot holds a mass above 8 to the lightest of its eight best-matching slots when its two best routing logits differ by less than 1, and P-both adds P-scale after the move.
The delta matrix stores $\bm W\in\mathbb R^{128\times64}$ per slot and writes $\bm W\leftarrow\bm W+\min(g_t,1)(\bm v_t-\bm W\hat{\bm k}_t)\hat{\bm k}_t^{\top}$.

\noindent\textbf{Video memories.}
The merge memory holds 2,304 prototypes with 8 positions each, and the wide merge memory holds 18,432 prototypes with one position each, and both add $\log\max(M_j,1)$ to the attention logit of each prototype.
The video variant of \ours holds 4,608 prototypes with 4 cells each and reads the cells without this bias.
A token matches a cell when the cosine similarity of their keys reaches 0.7, a match overwrites the key and value of the cell, and an unmatched token replaces the least frequently written cell.
Cells enter the attention of the host as key--value tokens at the positions of their source frames.
We implement ProtoKV token by token in the same harness and with the same frame budget, with a step of 0.05 or 1.

\section{Text Evaluations}
\label{sec:supp_text}

All text streams come from English books of Project Gutenberg, with 16 books each for validation, test, and the held-out evaluation, and no work shared between them.
This section gives the streams and then the protocol and the supplementary results of each evaluation.

\subsection{Text Streams}
\label{sec:supp_streams}

A stream is a window of 3,584 prose tokens in which inserted sentences set an old number, a color, and a new number (\cref{tab:supp_templates}), followed by the question Q1 or Q2.
Windows lie within the central 5--92\% of a book and at least 256 tokens apart, and a window is rejected when more than 5\% of its letters are upper case or a 16-gram repeats.
Digits and the vocabulary of keys, names, and colors are removed from the prose, so every number and color comes from an inserted fact, and all facts precede the exact window when the question is read.
Base$N$ writes $N$ copies of the old fact, the color, and one correction in the same or a changed frame, NoCorr$N$ removes the correction, and Serial4 writes four corrections.
Candidate accuracy picks the most probable of 22 candidate numbers or 8 colors, greedy accuracy picks the most probable token of the vocabulary, and $\Delta$NLL scores the same windows without facts.

\begin{table*}[t]
\centering
\begin{tcolorbox}[enhanced, colback=sentbg, colframe=sentframe, boxrule=0.4pt, arc=2pt,
  left=6pt, right=6pt, top=4pt, bottom=4pt, middle=3pt, boxsep=0pt,
  segmentation style={sentframe, dashed, line width=0.4pt}]
\footnotesize\frenchspacing
\renewcommand{\arraystretch}{1.2}
\begin{tabular}{@{}>{\leavevmode\sffamily\color{sentlabel}}p{1.3cm}@{}>{\sentfont\color{senttext}}l@{}}
Old fact & The position number of locker \ph{key} is \ph{v}.\\
Color & The door color of locker \ph{key} is \ph{v}.\\
Same & Correction: the position number of locker \ph{key} is \ph{v}.\\
Diff & Update for locker \ph{key}: the position number has changed to \ph{v}.\\
\end{tabular}
\tcblower
\footnotesize\frenchspacing
\renewcommand{\arraystretch}{1.2}
\begin{tabular}{@{}>{\leavevmode\sffamily\color{sentlabel}}p{1.3cm}@{}>{\sentfont\color{senttext}}l@{}}
Q1 & What is the current position number of locker \ph{key}? The current position number of locker \ph{key} is\\
Q2 & What is the door color of locker \ph{key}? The door color of locker \ph{key} is\\
\end{tabular}
\end{tcolorbox}
\caption{\textbf{Sentences of the locker template.} Same and Diff are the two frames of a correction, and Q1 and Q2 end where the model continues. The room template reads \sent{the room number of guest \ph{key}}, and the magic template reads \sent{the special magic number for \ph{key}}.}
\label{tab:supp_templates}
\end{table*}

\subsection{Write Property Analysis}
\label{sec:supp_analysis}

\noindent\textbf{Protocol.}
The protocol of \cref{sec:analysis} was registered before the test windows were drawn, 8 from each of the 16 test books, and two later amendments, both made before any statistic of the analysis, changed only a numerical tolerance and the parsing of error records.
Each comparison weights the books equally and uses a one-sided paired $t$ test, two one-sided tests for equivalence, or an exact sign test over books for the capture law.

\noindent\textbf{Results.}
\cref{tab:supp_hyp} lists the five registered hypotheses, which form one Holm family at $\alpha=0.05$.
All five hold, with adjusted $p$-values below 0.002.

\begin{table}[t]
\centering
\footnotesize
\setlength{\tabcolsep}{0pt}
\begin{tabular*}{\linewidth}{@{\extracolsep{\fill}}lcc@{}}
\toprule
hypothesis & estimate [95\% CI] & Holm $p$\\
\midrule
Valley at four copies & 2.68 [2.50, 2.86] & $1.4\times10^{-9}$\\
Copies in one block & 2.11 [1.90, 2.33] & $1.9\times10^{-5}$\\
Routing capture & 16 of 16 books & $4.6\times10^{-5}$\\
Light vs.\ heavy slot & 7.20 [6.82, 7.57] & $1.7\times10^{-3}$\\
Serial corrections & $-78.9$ [$-86.1$, $-71.7$] & $1.7\times10^{-3}$\\
\bottomrule
\end{tabular*}
\caption{\textbf{Registered hypotheses of the write analysis.} Each row reports the main contrast of a hypothesis, with a two-sided 95\% $t$ interval over 16 test books: the margin gain in nats of one over four copies, of one block over spread copies, and of a light over a heavy slot, the number of books in which capture predicts best, and the accuracy change in points of four corrections over one. Each hypothesis combines several registered tests, and $p$ is the largest of their $p$-values after Holm correction over the five hypotheses. All five hold.}
\label{tab:supp_hyp}
\end{table}

\subsection{Method Test}
\label{sec:supp_method}

\noindent\textbf{Protocol.}
The method specification was registered on 31 October 2026, before any method ran on the test split, and \ours was selected on the validation books (\cref{sec:search}).
Single uses greedy Q1 accuracy after Base4, Serial and Color use candidate Q1 and Q2 accuracy after Serial4, and Uncorr.\ averages candidate Q1 accuracy over NoCorr1, 4, 16, and 64.
Four paired one-sided $t$ tests over the 16 books run in a fixed order, and each runs only after the previous one holds.

\noindent\textbf{Results.}
As shown in \cref{tab:supp_method_tests}, all four tests hold, and so does the separate test of P-both against KVM.
For example, \ours raises Serial by 88.3 points over KVM, 95\% CI [80.0, 96.5].
The ablation P-addr, which moves the correction without rescaling, keeps the 7.0\% serial accuracy of KVM, and \cref{tab:cond} splits the main metrics by condition.

\begin{table}[t]
\centering
\footnotesize
\setlength{\tabcolsep}{0pt}
\begin{tabular*}{\linewidth}{@{\extracolsep{\fill}}>{\raggedright\arraybackslash}p{0.33\linewidth}ccc@{}}
\toprule
test & bound & estimate [95\% CI] & $p$\\
\midrule
Serial vs.\ KVM & $>0$ & 88.3 [80.0, 96.5] & $2.3{\times}10^{-13}$\\
Serial vs.\ $2\times$ slots & $>0$ & 93.0 [88.1, 97.8] & $4.2{\times}10^{-17}$\\
Color log-prob.\ vs.\ KVM & $>-0.25$ & 0.27 [0.19, 0.35] & $3.7{\times}10^{-10}$\\
Uncorr.\ vs.\ KVM & $>-8$ & $-0.4$ [$-1.2$, 0.4] & $2.3{\times}10^{-12}$\\
\midrule
P-both, Serial vs.\ KVM & $>0$ & 36.7 [26.0, 47.5] & $1.3{\times}10^{-6}$\\
\bottomrule
\end{tabular*}
\caption{\textbf{Registered tests of the text method test.} Estimates are paired differences of \ours or P-both over 16 test books, in points except the color log-probability in nats, and $p$ is one-sided against the bound. The first four rows form one ordered family, and every test holds.}
\label{tab:supp_method_tests}
\end{table}

\begin{table}[t]
\centering
\footnotesize
\setlength{\tabcolsep}{0pt}
\begin{tabular*}{\linewidth}{@{\extracolsep{\fill}}lcccccc@{}}
\toprule
\multirow{2}{*}{method} & \multicolumn{4}{c}{Uncorr., NoCorr$N$ (\%) $\uparrow$} & \multicolumn{2}{c}{Single (\%) $\uparrow$}\\
\cmidrule(lr){2-5}\cmidrule(lr){6-7}
& 1 & 4 & 16 & 64 & Same & Diff\\
\midrule
KVM & 98.4 & \textbf{100.0} & \textbf{100.0} & 99.2 & 4.7 & 4.7\\
KVM, $2\times$ slots & \textbf{99.2} & \textbf{100.0} & \textbf{100.0} & \textbf{100.0} & 3.1 & 3.9\\
P-scale & 96.1 & 97.7 & 93.8 & \textbf{100.0} & 98.4 & \textbf{100.0}\\
Adaptive step & 89.8 & 84.4 & 69.5 & 87.5 & 96.9 & \textbf{100.0}\\
P-both & 96.9 & 99.2 & 96.1 & 99.2 & 96.9 & \textbf{100.0}\\
Delta matrix & 96.9 & \textbf{100.0} & \textbf{100.0} & \textbf{100.0} & 99.2 & \textbf{100.0}\\
Cells, BF16 & 98.4 & \textbf{100.0} & \textbf{100.0} & \textbf{100.0} & 97.7 & 97.7\\
\ours & 96.9 & 99.2 & \textbf{100.0} & \textbf{100.0} & \textbf{100.0} & 99.2\\
\ours, gate-aware & 97.7 & 99.2 & \textbf{100.0} & \textbf{100.0} & \textbf{100.0} & 97.7\\
\bottomrule
\end{tabular*}
\caption{\textbf{Text test split by condition.} Accuracies are in \% over 128 streams per condition, with Uncorr.\ split by the number of copies and Single by the sentence frame of the correction. \ours stays high in every condition.}
\label{tab:cond}
\end{table}

\subsection{Standard Benchmarks}
\label{sec:supp_standard}

\noindent\textbf{Protocol.}
We use the LM Evaluation Harness~\cite{biderman2024lessons} with seed 0 for NIAH-S1, S2, and S3 of RULER at 4K to 32K tokens with 500 samples each, the full RULER suite at 4K tokens, the few-shot subset of LongBench, six short-context tasks, and 100 chapters of TextbookChapters.
Before the runs, our KVM matched the reported NIAH-S1 and RULER results, and KVM and \ours gave identical logits on 8 inputs that never reach the memory.

\begin{figure}[t]
\centering
\includegraphics[width=\linewidth]{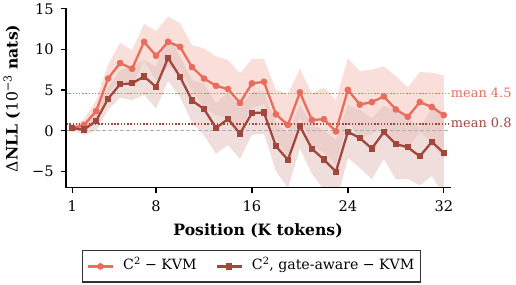}
\caption{\textbf{Loss along TextbookChapters.} Change in next-token loss of \ours and of \ours with gate-aware eviction relative to KVM in blocks of 1K tokens over 100 chapters, with 95\% intervals. Gate-aware eviction keeps the mean change within $10^{-3}$ nats per token.}
\label{fig:textbook}
\end{figure}

\noindent\textbf{Results.}
\cref{tab:standard} summarizes the four benchmarks.
\ours matches KVM exactly on the six short-context tasks and raises the RULER average from 33.7\% to 34.1\%, with the largest gains on multi-query retrieval (+4.8 points) and multi-value retrieval (+3.7 points), where the cells keep the values of different keys apart.
Over 32K-token chapters, the loss of \ours stays within 0.2\% of KVM on average, and within 0.04\% with gate-aware eviction (\cref{fig:textbook}), so the cells add updates while preserving the language ability of the host.

\begin{table}[t]
\centering
\footnotesize
\setlength{\tabcolsep}{0pt}
\begin{tabular*}{\linewidth}{@{\extracolsep{\fill}}>{\raggedright\arraybackslash}p{0.66\linewidth}cc@{}}
\toprule
benchmark & KVM & \ours\\
\midrule
Short-context, 6 tasks~\cite{paperno2016lambada,bisk2020piqa,sakaguchi2021winogrande,clark2018arc,zellers2019hellaswag} $\uparrow$ & 47.2 & 47.2\\
RULER, 4K tokens~\cite{hsieh2024ruler} $\uparrow$ & 33.7 & \textbf{34.1}\\
LongBench, few-shot~\cite{bai2024longbench} $\uparrow$ & \textbf{24.2} & 23.0\\
TextbookChapters~\cite{chevalier2024tutors}, $\Delta$NLL $\downarrow$ ($\times10^{-3}$) & 0 & 4.5\\
\bottomrule
\end{tabular*}
\caption{\textbf{Standard benchmarks.} The first three rows report macro-averaged scores in \%, and $\Delta$NLL is the loss change per token over 32K tokens. \ours matches KVM on short inputs and gains on RULER.}
\label{tab:standard}
\end{table}

As shown in \cref{tab:supp_niah}, gate-aware eviction stays within 0.4 points of KVM or above it at every length, and raises accuracy over KVM by 11.0 points on NIAH-S2 at 8K tokens and by 7.8 points on NIAH-S3 at 4K tokens.

\begin{table}[t]
\centering
\footnotesize
\setlength{\tabcolsep}{0pt}
\begin{tabular*}{\linewidth}{@{\extracolsep{\fill}}lccc@{}}
\toprule
length & KVM & \ours & \ours, gate-aware\\
\midrule
\multicolumn{4}{@{}l}{NIAH-S1}\\
4K tokens & 99.0 & \textbf{99.2} & \textbf{99.2}\\
8K tokens & \textbf{99.4} & \textbf{99.4} & \textbf{99.4}\\
16K tokens & \textbf{99.0} & 98.8 & 98.8\\
32K tokens & \textbf{99.0} & 98.6 & 98.6\\
\midrule
\multicolumn{4}{@{}l}{NIAH-S2}\\
4K tokens & 97.4 & 95.8 & \textbf{99.4}\\
8K tokens & 67.6 & 56.4 & \textbf{78.6}\\
16K tokens & \textbf{3.6} & 2.4 & 3.2\\
32K tokens & \textbf{2.4} & \textbf{2.4} & \textbf{2.4}\\
\midrule
\multicolumn{4}{@{}l}{NIAH-S3}\\
4K tokens & 74.6 & 76.6 & \textbf{82.4}\\
8K tokens & 16.0 & 12.4 & \textbf{17.0}\\
16K tokens & \textbf{0.8} & 0.6 & 0.6\\
32K tokens & \textbf{0.8} & 0.6 & 0.6\\
\bottomrule
\end{tabular*}
\caption{\textbf{NIAH by length.} Accuracy in \% on 500 samples per task and length, with the samples of \cref{tab:standard}. Gate-aware eviction keeps the needle that LRU evicts.}
\label{tab:supp_niah}
\end{table}

\subsection{Held-out Books}
\label{sec:supp_books}

We draw 8 windows from each of 16 further books and evaluate the locker, room, and magic templates at 3,584 tokens and the locker template at 8,192 and 16,384 tokens (\cref{tab:supp_long}).
Update accuracy averages the Base and Serial conditions, and retention averages the NoCorr conditions.
As shown in \cref{tab:general} and \cref{tab:supp_general}, \ours raises update accuracy from 35--50\% to 99--100\% in every template and keeps it above 95\% up to 16K tokens.
The rows by length use the fact positions of \cref{tab:supp_long}, with four copies of the old fact, whereas the template rows average all numbers of copies.
\cref{tab:copies} splits the update accuracy at 3,584 tokens by the number of copies of the old fact.

\begin{table}[t]
\centering
\footnotesize
\setlength{\tabcolsep}{0pt}
\begin{tabular*}{\linewidth}{@{\extracolsep{\fill}}lrccccc@{}}
\toprule
\multirow{2}{*}{method} & \multirow{2}{*}{bytes} & \multicolumn{4}{c}{copies of the old fact} & \multirow{2}{*}{Serial}\\
\cmidrule(lr){3-6}
& & 1 & 4 & 16 & 64 & \\
\midrule
KVM & 516 & 76.0 & 3.9 & 45.2 & 72.1 & 9.4\\
KVM, $2\times$ slots & 1,032 & 84.5 & 3.8 & 41.9 & 75.9 & 7.6\\
\ours & 804 & \textbf{99.9} & \textbf{99.9} & \textbf{99.5} & \textbf{99.1} & \textbf{99.2}\\
\ours, gate-aware & 814 & 99.7 & 99.6 & 98.8 & 99.0 & 98.2\\
\midrule
$\Delta_{\mathrm{KVM}}$ of \ours & & \up{23.8} & \up{96.0} & \up{54.3} & \up{27.0} & \up{89.8}\\
\bottomrule
\end{tabular*}
\caption{\textbf{Update accuracy by the number of copies.} Candidate accuracy in \% over 16 held-out books and three templates at 3,584 tokens, with the correction after 1 to 64 copies of the old fact and after four successive corrections (Serial). Both summed memories drop to 4\% after four copies, and \ours updates the fact for every number of copies.}
\label{tab:copies}
\end{table}

\begin{table}[t]
\centering
\footnotesize
\setlength{\tabcolsep}{0pt}
\begin{tabular*}{\linewidth}{@{\extracolsep{\fill}}rcccc@{}}
\toprule
length $L$ & Old copies & Color & Correction & Serial\\
\midrule
3,584 & 544--832 & 1,824 & 2,080 & 2,080--2,464\\
8,192 & 544--1,984 & 4,128 & 4,896 & 4,896--5,280\\
16,384 & 544--4,032 & 8,224 & 9,760 & 9,760--10,144\\
\bottomrule
\end{tabular*}
\caption{\textbf{Fact positions in the long streams.} Each entry is the first token of a fact, and a range spans the four copies or the four serial corrections. The question starts at token $L$.}
\label{tab:supp_long}
\end{table}

\begin{table}[t]
\centering
\footnotesize
\setlength{\tabcolsep}{0pt}
\begin{tabular*}{\linewidth}{@{\extracolsep{\fill}}lcccccc@{}}
\toprule
\multirow{2}{*}{setting} & \multicolumn{2}{c}{KVM} & \multicolumn{2}{c}{\ours} & \multicolumn{2}{c}{Gate-aware}\\
\cmidrule(lr){2-3}\cmidrule(lr){4-5}\cmidrule(lr){6-7}
& upd.$\uparrow$ & ret.$\uparrow$ & upd.$\uparrow$ & ret.$\uparrow$ & upd.$\uparrow$ & ret.$\uparrow$\\
\midrule
Locker & 49.7 & \textbf{99.6} & \textbf{99.0} & 98.6 & 98.5 & 99.0\\
Room & 49.8 & \textbf{99.8} & \textbf{100.0} & 98.4 & 99.8 & 99.0\\
Magic & 35.1 & \textbf{99.6} & \textbf{99.6} & 98.4 & 99.1 & 98.6\\
\midrule
3,584 tokens & 50.3 & \textbf{100.0} & \textbf{96.4} & \textbf{100.0} & 95.1 & 99.2\\
8,192 tokens & 35.4 & \textbf{100.0} & 99.5 & 88.3 & \textbf{99.7} & 93.8\\
16,384 tokens & 43.5 & \textbf{100.0} & 99.7 & 84.4 & \textbf{100.0} & 91.4\\
\midrule
KVM-sqrt16 & 30.2 & \textbf{99.8} & \textbf{62.2} & 98.8 & 62.0 & 99.0\\
KVM-sat-SWA256 & 59.5 & 100.0 & 80.5 & 100.0 & \textbf{81.4} & 100.0\\
\bottomrule
\end{tabular*}
\caption{\textbf{Update and retention on held-out books.} Update (Upd.) and retention (Ret.) are candidate accuracies in \% over 16 books, for three templates at 3,584 tokens, the locker template at three lengths, and two growing-state checkpoints, where KVM denotes each checkpoint. \ours updates facts in every setting.}
\label{tab:supp_general}
\end{table}

\subsection{Growing-State Checkpoints}
\label{sec:supp_growing}

KVM also releases checkpoints whose number of slots grows with the stream, with a budget of $16\sqrt n$ slots for $n$ tokens or a saturating budget in a hybrid with sliding-window layers.
Tokens that do not open a new slot still merge into a slot sum, so the analysis of \cref{sec:analysis} applies to these writes.
We select 17 and 18 heads by the procedure of \cref{sec:supp_hosts} and evaluate the held-out locker streams of 3,584 tokens.
As shown in \cref{tab:supp_growing}, \ours raises serial accuracy by 42 and 51 points, while uncorrected facts and color stay within one point of the host.

\begin{table}[t]
\centering
\footnotesize
\setlength{\tabcolsep}{0pt}
\begin{tabular*}{\linewidth}{@{\extracolsep{\fill}}llcccc@{}}
\toprule
\multirow{2}{*}{checkpoint} & \multirow{2}{*}{method} & \multicolumn{2}{c}{update $\uparrow$} & \multicolumn{2}{c}{retention $\uparrow$}\\
\cmidrule(lr){3-4}\cmidrule(l){5-6}
& & Update & Serial & Uncorr. & Color\\
\midrule
KVM-sqrt16 & KVM & 30.2 & 17.2 & \textbf{99.8} & 97.8\\
 & \ours & \textbf{62.2} & \textbf{59.4} & 98.8 & \textbf{98.6}\\
KVM-sat-SWA256 & KVM & 59.5 & 3.1 & \textbf{100.0} & \textbf{100.0}\\
 & \ours & \textbf{80.5} & \textbf{53.9} & \textbf{100.0} & \textbf{100.0}\\
\bottomrule
\end{tabular*}
\caption{\textbf{Checkpoints with growing state.} Candidate accuracies are in \% on the held-out locker streams of 3,584 tokens. \ours transfers to both checkpoints without changes to the method.}
\label{tab:supp_growing}
\end{table}

\subsection{Gate-Aware Eviction}
\label{sec:supp_gate}

\begin{figure}[t]
\centering
\includegraphics[width=\linewidth]{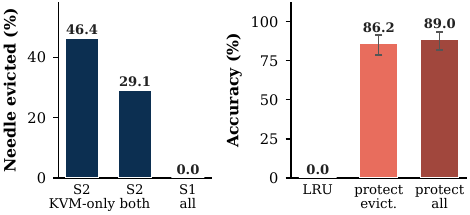}
\caption{\textbf{Eviction of the needle.} Left: needle digits that LRU evicts in NIAH-S2 samples that only KVM answers or that both memories answer, and in NIAH-S1. Right: accuracy of \ours on the 109 samples that only KVM answers, with LRU and with the needle cells protected from eviction or from eviction and overwrite. LRU eviction explains most of the loss on NIAH-S2.}
\label{fig:trace}
\end{figure}

\noindent\textbf{Diagnosis.}
We trace the cells of the 17 replaced heads on NIAH-S2 at 8K tokens and protect the cells of the needle from eviction, or from eviction and overwrite (\cref{fig:trace}).

\noindent\textbf{Protocol.}
The declaration was frozen on 4 November 2026, after the rule was selected on validation data against a rule that admits a new cell only above a gate threshold, with $g_{\max}=4$ fixed in advance.
The confirmation uses new NIAH samples from seed 2001 with NIAH-S2 at 8K tokens as the primary endpoint, and the comparisons on the test split and the held-out books reuse the results of KVM and \ours after a bitwise check of the LRU path.

\noindent\textbf{Results.}
As shown in \cref{tab:gate}, the rule raises accuracy on the primary endpoint from 60.4\% to 78.2\%, above the 67.4\% of KVM.

\begin{table}[t]
\centering
\footnotesize
\setlength{\tabcolsep}{0pt}
\begin{tabular*}{\linewidth}{@{\extracolsep{\fill}}lccccc@{}}
\toprule
\multirow{2}{*}{task} & \multirow{2}{*}{KVM} & \multicolumn{2}{c}{\ours} & \multicolumn{2}{c}{$\Delta$ of gate-aware}\\
\cmidrule(lr){3-4}\cmidrule(l){5-6}
& & LRU & gate-aware & vs.\ KVM & vs.\ LRU\\
\midrule
NIAH-S2, 8K & 67.4 & 60.4 & \textbf{78.2} & \up{10.8} & \up{17.8}\\
NIAH-S2, 4K & \textbf{99.0} & 97.4 & \textbf{99.0} & \nc{0.0} & \up{1.6}\\
Serial, text test & 7.0 & \textbf{95.3} & 94.5 & \up{87.5} & \nc{$-$0.8}\\
\bottomrule
\end{tabular*}
\caption{\textbf{Gate-aware eviction.} Accuracies are in \% on 500 new NIAH samples from seed 2001 per task and on the text test split for Serial. $\Delta$ gives the difference of the gate-aware rule, with 95\% bootstrap intervals of [6.8, 14.6] against KVM and [13.6, 22.0] against LRU at 8K tokens. The gate-aware rule keeps the needle that LRU evicts and keeps the updates of \ours.}
\label{tab:gate}
\end{table}

\subsection{Design Choices}
\label{sec:supp_design}

\cref{tab:tau,tab:heads} summarize the match threshold and the replaced heads, and \cref{tab:supp_heads} gives the per-variant values behind \cref{tab:heads}.
On validation streams, eight cells per slot raise uncorrected accuracy from 89.1\% to 92.2\% but lower serial accuracy from 89.6\% to 86.8\% at 1,348 bytes per slot, so four cells give the better balance.
Replacing all 192 heads raises $\Delta$NLL by a factor of 4 to 6 for every variant.

\begin{table}[t]
\centering
\footnotesize
\begin{minipage}[t]{0.49\linewidth}
\centering
\setlength{\tabcolsep}{0pt}
\begin{tabular*}{\linewidth}[t]{@{\extracolsep{\fill}}lccc@{}}
\toprule
\multirow{2}{*}{$\tau$} & \multirow{2}{*}{upd.$\uparrow$} & \multicolumn{2}{c}{retention$\uparrow$}\\
\cmidrule(l){3-4}
& & uncorr. & color\\
\midrule
0.7 (\ours) & \textbf{98.6} & 99.5 & 97.2\\
0.8 & 94.9 & 99.5 & \textbf{99.1}\\
0.9 & 84.0 & \textbf{100.0} & 98.6\\
\bottomrule
\end{tabular*}
\caption{\textbf{Match threshold.} Accuracies in \% averaged over three templates.}
\label{tab:tau}
\end{minipage}\hfill
\begin{minipage}[t]{0.47\linewidth}
\centering
\setlength{\tabcolsep}{0pt}
\begin{tabular*}{\linewidth}[t]{@{\extracolsep{\fill}}lcc@{}}
\toprule
\multirow{2}{*}{heads} & \multirow{2}{*}{Serial$\uparrow$} & \multirow{2}{*}{$\Delta$NLL$\downarrow$}\\
\\
\midrule
0 (KVM) & 0.7 & 0\\
17 (\ours) & \textbf{91.7--94.4} & \textbf{2.4--5.5}\\
192 & 81.2--87.5 & 13.3--21.8\\
\bottomrule
\end{tabular*}
\caption{\textbf{Replaced heads.} Ranges over four variants, with $\Delta$NLL in $10^{-3}$ nats.}
\label{tab:heads}
\end{minipage}
\end{table}

\begin{table}[t]
\centering
\footnotesize
\setlength{\tabcolsep}{0pt}
\begin{tabular*}{\linewidth}{@{\extracolsep{\fill}}lcccc@{}}
\toprule
\multirow{3}{*}{variant} & \multicolumn{2}{c}{17 heads (\ours)} & \multicolumn{2}{c}{192 heads}\\
\cmidrule(lr){2-3}\cmidrule(lr){4-5}
& Serial $\uparrow$ & $\Delta$NLL $\downarrow$ & Serial $\uparrow$ & $\Delta$NLL $\downarrow$\\
& (\%) & ($\times10^{-3}$) & (\%) & ($\times10^{-3}$)\\
\midrule
Cells, $r=2$ & \textbf{93.1} & \textbf{5.3} & 84.7 & 21.7\\
Cells, $r=4$, mass-evicted & \textbf{94.4} & \textbf{3.3} & 87.5 & 14.3\\
Cells, $r=2$, INT8/INT4 & \textbf{92.4} & \textbf{5.5} & 81.2 & 21.8\\
Delta matrix & \textbf{91.7} & \textbf{2.4} & 87.5 & 13.3\\
\bottomrule
\end{tabular*}
\caption{\textbf{Replaced heads on validation streams.} Serial is greedy Q1 accuracy in \% averaged over one, four, and 64 copies before the corrections, and $\Delta$NLL is in $10^{-3}$ nats per token. The variants come from the write rule search of \cref{sec:search}. Replacing all heads raises the loss on prose for every variant.}
\label{tab:supp_heads}
\end{table}

\section{Video Evaluations}
\label{sec:supp_video}

\subsection{Synthetic Streams}
\label{sec:supp_synth}

Each family fixes a scene photograph with a sign that shows a two-digit number and a mug in one of six colors.
A stream shows 224 preamble frames, $N$ frames of the old number, $k$ changes of $m$ frames each, and $D$ distractor frames before the question, at 448$\times$448 pixels and 1\,fps.
Other COCO~\cite{lin2014coco} photographs under the CC BY 2.0 licence fill the preamble and the distractors, with disjoint photographs for validation and held-out families, and each frame adds a small translation, a brightness and contrast change, and noise.
Q1 asks for the most recent number on the sign and Q2 for the color of the mug, each with four options.
The held-out evaluation uses 64 families in the 8 conditions of \cref{tab:supp_video_conditions}.

\begin{table}[t]
\centering
\footnotesize
\setlength{\tabcolsep}{0pt}
\begin{tabular*}{\linewidth}{@{\extracolsep{\fill}}lcccc@{}}
\toprule
condition & $N$ & $k\times m$ & $D$ & Metric\\
\midrule
Base, $N{=}4$ & 4 & $1\times4$ & 128 & M1\\
Base, $N{=}16$ & 16 & $1\times4$ & 128 & M1\\
Base, $N{=}64$ & 64 & $1\times4$ & 128 & M1\\
Base, $m{=}1$ & 16 & $1\times1$ & 128 & M1\\
Base, $m{=}16$ & 16 & $1\times16$ & 128 & M1\\
Serial & 16 & $4\times4$ & 128 & M1\\
No change & 16 & -- & 128 & M2\\
Near change & 16 & $1\times4$ & 0 & M3\\
\bottomrule
\end{tabular*}
\caption{\textbf{Conditions of the synthetic held-out split.} $N$ frames show the old number, $k$ changes show $m$ frames each, and $D$ distractor frames precede the question.}
\label{tab:supp_video_conditions}
\end{table}

\subsection{RTV-Bench Subset}
\label{sec:supp_rtv}

We keep the RTV-Bench questions that are asked at several timestamps of a video (question type 2) and group the questions that share a scene, a video, an official group, and a normalized stem.
Within a group ordered by deadline, a question enters the subset when its answer differs from that of the previous question, the options are identical and distinct, both deadlines lie within the video, and $\lfloor t_{\mathrm{new}}\rfloor-\lfloor t_{\mathrm{old}}\rfloor\ge48$\,s.
This rule selects 847 questions from 383 videos, and seven sports-camera videos that cannot be decoded leave 824 questions from 376 videos.

\subsection{Protocol}
\label{sec:supp_video_protocol}

The protocol was frozen on 3 November 2026, before any method ran on held-out video.
SWA, the two merge memories, and \ours run on the synthetic split and on RTV-Bench, and the merge memories also run with the read of \ours, without the mass bias.
ProtoKV runs with both steps on the synthetic split, which measures update and retention separately.
M1 (update) averages Q1 accuracy over the six change conditions, M2 (retention) and M3 (near) report Q1 accuracy without a change and with a change inside the exact window, and R1 and R2 (outdated) give the accuracy and the rate of the outdated answer on RTV-Bench.
Superiority intervals come from a paired family bootstrap or a video-cluster bootstrap with 10,000 resamples, and non-inferiority uses paired-binomial score intervals or video-cluster BCa intervals.
An undecodable synthetic family or RTV-Bench video is excluded for every method.

\noindent\textbf{Results.}
As shown in \cref{tab:supp_video_tests}, the superiority tests against the two merge memories hold after Holm correction on both datasets, the test against ProtoKV holds on the synthetic split, and \ours keeps more unchanged facts than the merge memory, with a lower bound of 39.3 points against a margin of $-5$ points.
\ours also exceeds ProtoKV with direct overwrite by 27.1 points [21.6, 32.8] on M1 and by 25.0 points [14.1, 35.9] on M2.
With the read of \ours, which omits the mass bias, the merge memory and the wide merge memory update 28.6\% and 27.1\% of the facts on the synthetic split, against 97.4\% for \ours, so the gain of \ours comes from the write rule.
The two steps of ProtoKV vary only the write step, which trades update for retention (\cref{tab:video}).
The registered comparison with ProtoKV uses the synthetic split, which measures both update and retention, and the merge memories, which share the prototype routing of ProtoKV, represent merge-based writes on RTV-Bench.

\begin{table}[t]
\centering
\footnotesize
\setlength{\tabcolsep}{0pt}
\begin{tabular*}{\linewidth}{@{\extracolsep{\fill}}>{\raggedright\arraybackslash}p{0.40\linewidth}ccc@{}}
\toprule
test & bound & estimate [95\% CI] & $p$\\
\midrule
\multicolumn{4}{@{}l}{Synthetic}\\
M1 vs.\ merge memory & $>0$ & 75.5 [70.6, 80.5] & $<10^{-4}$\\
M1 vs.\ wide merge memory & $>0$ & 78.4 [75.0, 81.8] & $<10^{-4}$\\
M1 vs.\ ProtoKV, $\alpha=0.05$ & $>0$ & 61.7 [56.8, 66.7] & $<10^{-4}$\\
M2 vs.\ merge memory & $>-5$ & 53.1 [39.3, 65.2] & --\\
M3 vs.\ SWA & $>-10$ & $-4.7$ [$-12.9$, 1.2] & --\\
\midrule
\multicolumn{4}{@{}l}{RTV-Bench}\\
R1 vs.\ merge memory & $>0$ & 5.5 [1.9, 9.1] & 0.0015\\
R1 vs.\ wide merge memory & $>0$ & 5.0 [2.0, 7.9] & 0.001\\
R1 vs.\ SWA & $>-3$ & $-2.5$ [$-5.1$, $-0.2$] & --\\
\bottomrule
\end{tabular*}
\caption{\textbf{Registered tests of the video evaluation.} Estimates are differences of \ours in points. Intervals come from the paired family bootstrap for M1, paired-binomial score intervals for M2 and M3, the video-cluster bootstrap for R1 against the merge memories, and the video-cluster BCa interval against SWA. $p$ is one-sided and Holm-corrected within each dataset for the superiority tests.}
\label{tab:supp_video_tests}
\end{table}

\section{Limitations and Future Work}
\label{sec:supp_limitations}

\ours addresses its cells with the keys of the frozen host.
In KVM, these keys describe the form of a statement more strongly than the entity it refers to, so facts about different entities that are stated in one form can address the same cell.
The cells do not depend on how the keys are produced.
Keys that separate entities, such as keys trained with the host or extended with a signature of the context, can therefore use the same write rule, and a learned match threshold and eviction rule are further steps toward compressed memories that stay current on open-ended streams.

\end{document}